\documentclass[10pt,twocolumn,letterpaper]{article}
\usepackage[pagenumbers]{cvpr}
\usepackage{amsmath,amssymb,amsfonts}
\usepackage{graphicx,booktabs}
\usepackage[skins]{tcolorbox}
\usepackage{iftex}
\usepackage{microtype}
\ifPDFTeX
  \usepackage[T1]{fontenc}
\else
  \usepackage[no-math]{fontspec}
\fi
\definecolor{cvprblue}{rgb}{0.21,0.49,0.74}
\definecolor{fxDark}{HTML}{33465A}
\definecolor{fxLight}{HTML}{F0F4F7}
\definecolor{fxInsightBack}{HTML}{EDF6FC}
\definecolor{fxInsightBorder}{HTML}{B8D5E9}
\definecolor{fxInsightTitle}{HTML}{285A7A}
\newtcolorbox{featureinsight}{%
  enhanced,
  colback=fxInsightBack,colframe=fxInsightBorder,
  boxrule=0.45pt,arc=4pt,outer arc=4pt,
  left=7pt,right=7pt,top=6pt,bottom=6pt,
  before skip=8pt,after skip=9pt,
  fontupper=\small\raggedright,
  shadow={0.6mm}{-0.6mm}{0mm}{black!12!white}}
\usepackage[pagebackref,breaklinks,colorlinks,allcolors=cvprblue,hypertexnames=false]{hyperref}
\newcommand{\dataset}{EvoBench}
\newcommand{\baseline}{EvoFX}
\title{EvoFX: Evolving Effects for Streaming Video Editing}
\definecolor{projectpink}{HTML}{D62776}
\newcommand*{\projectpageurl}{glimmer-antgroup.github.io/EvoFX}
\newcommand*{\projectpagelink}{%
  Project Page:\enspace\projecturltext}
\newcommand*{\projecturltext}{%
  \href{https://\projectpageurl}{%
    \textcolor{projectpink}{%
      \renewcommand*{\UrlFont}{\fontfamily{lmtt}\fontseries{b}\selectfont}%
      \expandafter\nolinkurl\expandafter{\projectpageurl}}}}

\newlength{\glimmerwordwidth}
\newcommand*{\glimmerwordmark}{%
  \settowidth{\glimmerwordwidth}{Glimmer Team}%
  \raisebox{-.031915\height}[0pt][0pt]{%
    \includegraphics[width=\glimmerwordwidth]{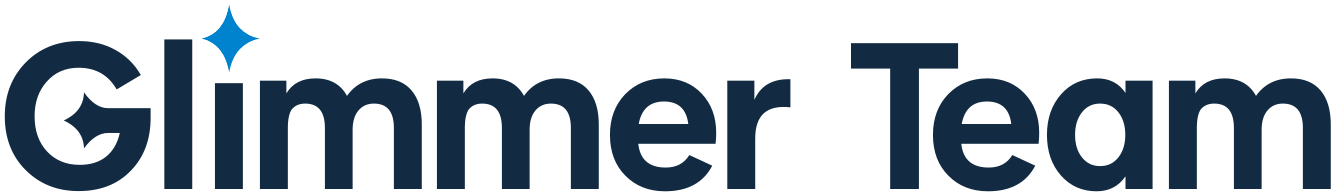}}}
\author{
Wenyue Li\textsuperscript{*} \quad Xiaojian Zhang\textsuperscript{*} \quad Wuyang Li\textsuperscript{*} \quad Kang Zhang \quad Jingjuan Zhao \quad An Cheng \\
Zhongjian Wang \quad Jialin Yang \quad Fuquan Gan \quad Jinjie Gu \quad Jingting Ding \\[0.35em]
\smash[b]{\begin{tabular}[t]{@{}c@{}}
  \glimmerwordmark{}, Ant Group\\[0.1em]
  {\normalsize\textsuperscript{*}\,Equal contribution.\qquad\projectpagelink}
\end{tabular}}%
}

\hypersetup{
  pdftitle={EvoFX: Evolving Effects for Streaming Video Editing},
  pdfauthor={Wenyue Li; Xiaojian Zhang; Wuyang Li; Kang Zhang; Jingjuan Zhao; An Cheng; Zhongjian Wang; Jialin Yang; Fuquan Gan; Jinjie Gu; Jingting Ding},
  pdfsubject={EvoFX and EvoBench},
  pdfkeywords={EvoFX, EvoBench, streaming video editing, evolving effects}
}
\begin{document}
\raggedbottom

\AddToShipoutPicture*{%
  \AtTextUpperLeft{\includegraphics[width=0.92in]{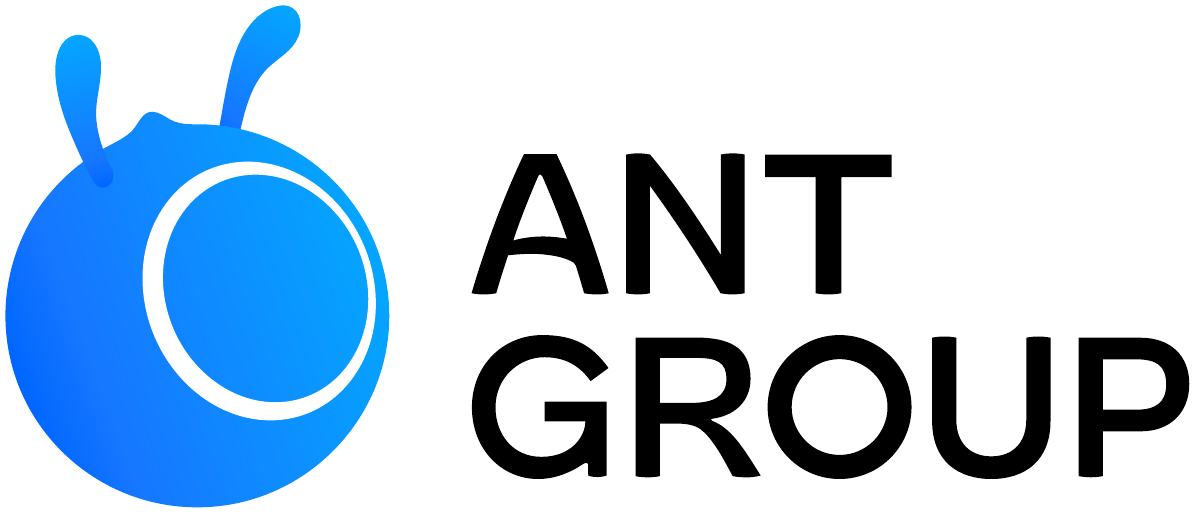}}%
}

\twocolumn[{%
  \renewcommand{\twocolumn}[1][]{#1}%
  \maketitle
  \begin{minipage}{\textwidth}
    \centering
    \includegraphics[width=0.95\textwidth]{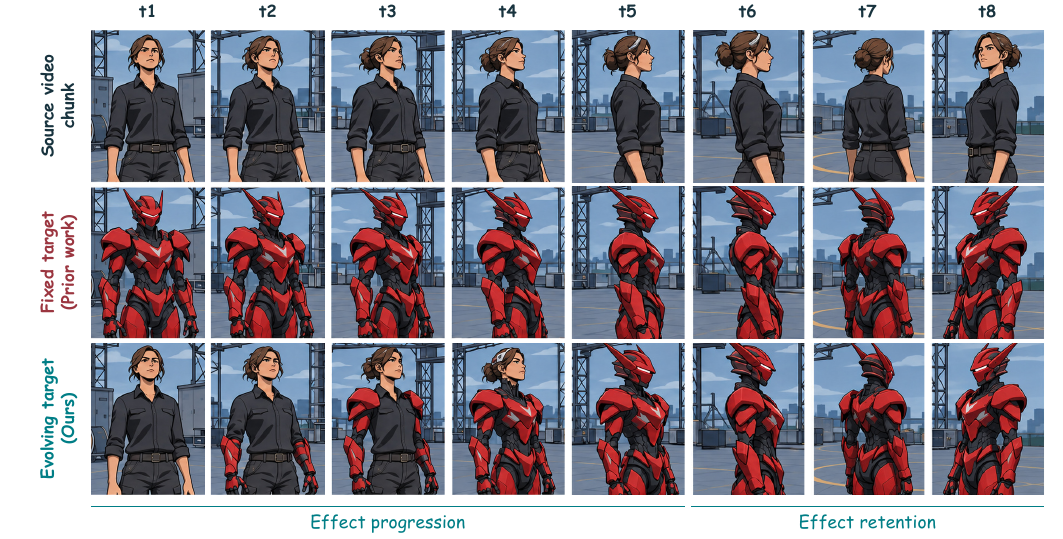}
    \captionsetup{hypcap=false,skip=3pt}
    \captionof{figure}{\textbf{Effect Progression and Retention.} For the same source, the schematic fixed target shows fully formed armor from the outset. In the EvoBench target, the armor forms in stages and persists across viewpoints.}
    \label{fig:teaser}
  \end{minipage}
  \par\vspace{10pt}
}]

\renewcommand{\endabstract}{\par}
\begin{abstract}
Effects such as water flooding a room or armor assembling around a moving person require video edits to depict gradual transformations and preserve established changes. We study \emph{evolving-effect streaming editing}, in which a model generates outputs incrementally as the source scene changes. We introduce \dataset{}, a benchmark with 419 source--target pairs across 16 effect families. It captures \emph{evolving effect trajectories}, \emph{subject--environment interaction}, and \emph{camera-viewpoint diversity}. The paired targets show how each effect begins, develops, and persists as the viewpoint changes and nearby objects respond. Across effect families, the median edited-area transition spans 34.41\% of clip duration, compared with approximately 1.15\% in the public comparison data. We further present \baseline{}, a streaming video-to-video (V2V) model that combines trajectory supervision with geometry-guided memory. Paired trajectories supervise effect progression, recent outputs provide context for temporal continuity, and memory preserves previously generated effect states. Retrieval uses spatial correspondence and temporal recency to recover relevant states when edited regions return to view. With memory enabled, \baseline{} ranks first among six streaming V2V models on VEFX-Reward (10.02/12) and in human evaluation (51.46/60). Its widest lead among the four process criteria is on ordered progression, which measures whether intermediate stages appear in the requested order.

\end{abstract}

\section{Introduction}
\label{sec:intro}

Streaming video editing~\cite{streamv2v,live2diff} turns live video into a canvas for interactive visual effects. Imagine water gradually filling a room or armor assembling around a person as they walk. Such experiences call for \emph{effects that evolve with the scene}: transformations must unfold over time, follow source motion, and preserve unaffected content.

Recent work has made streaming video editing fast enough for interactive use. Some methods reuse historical features or combine causal attention with cached denoising to maintain temporal consistency~\cite{streamv2v,live2diff}. Others combine autoregressive modeling with distillation or few-step sampling for efficient, continuous editing~\cite{joyaiedit,editstream}. These methods keep edits consistent as new frames arrive.

However, existing streaming models struggle with \emph{effect progression} and \emph{state retention} in moving scenes. Armor present from the first frame can remain temporally coherent while \textbf{skipping the assembly process} (\cref{fig:teaser}). When the camera returns, fully formed armor may disappear or the assembly process may restart. Evolving effects require both \emph{meaningful stages in order} and \emph{persistence of attained changes} when a surface returns to view.

We study \textbf{evolving-effect streaming video editing}, which requires both \emph{progression} through ordered intermediate stages and \emph{retention} of attained changes as subjects move and viewpoints change. Two gaps hinder these capabilities: scarce training data depicting complete effect trajectories and the lack of memory mechanisms that explicitly track an effect's evolving state. Addressing them requires supervision for how transformations unfold and memory that updates to preserve their accumulated changes.

To this end, we introduce \textbf{\dataset{}}, a benchmark for evolving effects in streaming video editing, with three defining characteristics. \emph{(1) Evolving effect trajectories} capture onset, ordered intermediate stages, and a sustained endpoint. \emph{(2) Subject--environment interaction} captures an effect's consequences for both the edited subject and surrounding objects. \emph{(3) Camera-viewpoint diversity} exposes different surfaces as the camera moves. Established edits must persist when those surfaces return to view. Together, these characteristics connect an effect's temporal development with its spatial consequences.

We further propose \textbf{\baseline{}}, a streaming video editing model with \emph{geometry-guided, dynamically updated long-term memory}. Our key insight is to use source views to establish spatial correspondence and generated outputs to record the effect's attained state. The memory pairs these views and outputs, incorporates new states as the effect progresses, and balances geometric coverage with recency during retrieval. Paired trajectories from \dataset{} teach the model how effects develop, while retrieved states and recent context guide continued progression and retention across viewpoints. Among the evaluated methods, \baseline{} ranks first on VEFX-Reward and in visual evaluation.

\textbf{Our contributions are as follows.}

\begin{itemize}
\item We study evolving-effect streaming editing through ordered progression and retention, distinguishing effect development from endpoint completion.
\item We introduce \dataset{}, whose source-aligned trajectories link effect progression, subject--environment interaction, and changing viewpoints, with separate evaluation of development, completion, and retention.
\item We present \baseline{}, which separates source-based spatial correspondence from generated edit states and uses geometry and recency to recall prior transformations.
\end{itemize}

\begin{figure}[!t]
\centering
\includegraphics[width=0.92\columnwidth]{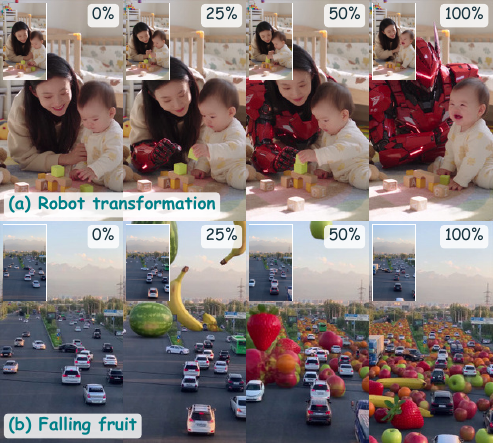}
\caption{\textbf{Paired Examples from \dataset{}.} At 0\%, 25\%, 50\%, and 100\% of each clip, the large frames show armor forming or fruit accumulating. Each inset shows the source at the same time.}
\label{fig:effect_overview}
\end{figure}

\begin{figure*}[!t]
\centering
\includegraphics[width=0.95\textwidth]{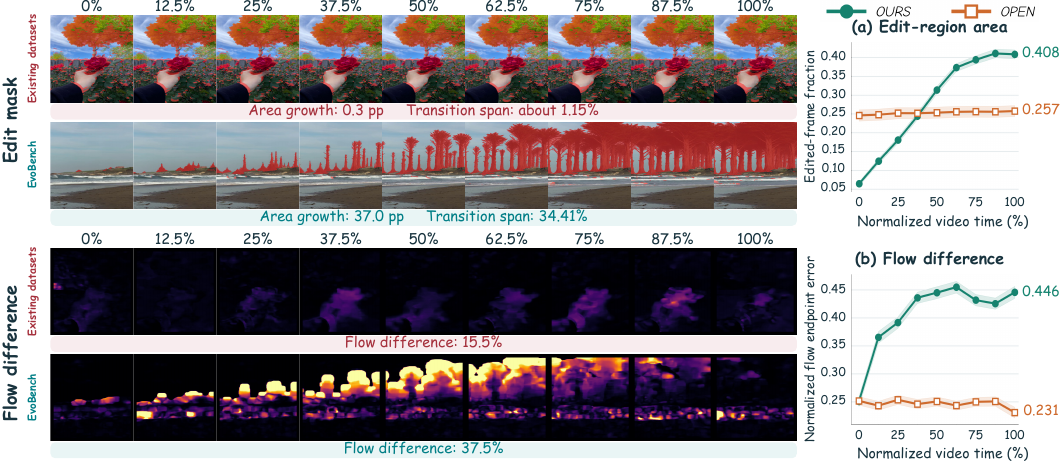}
\caption{\textbf{Edit Extent and Motion Comparison.} Left: change masks and flow differences. \emph{Transition span} is the fraction of clip duration between the first crossings of 10\% and 90\% of the baseline-to-peak increase in edited area. We report the median of the family medians across 16 effect families. Right: edited-area fraction and normalized flow difference for \dataset{} (Ours) and selected public pairs (Open).}
\label{fig:data_pairs}
\label{fig:edit_trajectories}
\end{figure*}

\section{Related Work}
\label{sec:related}

\noindent\textbf{Generative Visual Effects.}
Source-conditioned editing methods preserve scene content while modifying selected regions or maintaining egocentric interactions~\cite{videopainter,egoedit}. A complementary line of work synthesizes dynamic effects from images or reference videos, using spatial and temporal controls, prompt optimization, or in-context conditioning~\cite{vfxcreator,pflow,vfxmaster,effectmaker}. RefVFX transfers a time-varying visual effect from a reference video to a target video or image~\cite{refvfx}. Our focus is the trajectory of an edit within a continuously moving source: the edit must follow the source action through its intermediate stages, affect the surrounding scene, and preserve established changes across viewpoints. Accordingly, \dataset{} pairs source videos with evolving targets to supervise these coupled requirements.

\noindent\textbf{Streaming Video Editing.}
One family of streaming V2V models reuses historical features or causal temporal context to stabilize incoming frames~\cite{streamv2v,live2diff}. Another adapts diffusion models to efficient causal or few-step editing through distillation and source-conditioned autoregressive generation~\cite{liveedit,editstream,joyaiedit,streamedit}. Architectural and serving optimizations further support interactive video synthesis and editing under latency constraints~\cite{sanastreaming,streamdiffusionv2}. Together, these directions improve continuity, source fidelity, and responsiveness. In evolving-effect editing, a fixed instruction can require different outputs at successive stages.

\noindent\textbf{Memory and Geometry.}
Recurrent and state-space models carry information from earlier sequence segments to later ones~\cite{rmt,videossm}. Spatial memory methods store and reuse past observations based on scene structure and viewpoint~\cite{smart,keepsake,spatia,lsmworld,worldmem}. CovRAG retrieves frames that cover additional regions of the target view~\cite{covrag}, while Memory-V2V retrieves prior edits for multi-turn video editing~\cite{memoryv2v}. Geometry estimators recover camera and scene information across views~\cite{vggt,infinitevggt}. For evolving effects, however, finding the same surface is only part of the problem: its edited appearance may have changed since the previous observation.

\section{EvoBench}
\label{sec:task}
\subsection{Task Formulation}
\label{sec:task_formulation}
Let $X_{1:T}$ be the source video and $d$ the editing instruction. The model generates output chunks over frame intervals $I_k=\{b_{k-1}+1,\ldots,b_k\}$, where $0=b_0<\cdots<b_K=T$. Given a sampling seed $\xi$, the output is
\begin{equation}
 \hat Y_{I_k}=F_\theta(X_{1:b_k},d,\mathcal H_{k-1};\xi),
 \label{eq:causal}
\end{equation}
where $\mathcal H_{k-1}$ caches source features and committed output latents from earlier chunks, with $\mathcal H_0=\varnothing$. All computations, including geometric estimation, use only the observed source prefix and committed outputs. Each effect specifies a region and ordered stages $(s^{(0)},\ldots,s^{(J)})$ with visible landmarks. Completing the task requires traversing these stages, even if the final state resembles the initial state.

The core task follows one effect from onset to a sustained endpoint while preserving unedited content. A hold maintains the effect state as scene motion continues. Newly visible surfaces should reflect the attained stage, while revisits enable comparison with earlier observations.

\subsection{Dataset Construction}
\label{sec:dataset_construction}
\dataset{} contains 419 pairs of long source and target videos across 16 effect families. Each target depicts a transformation from onset through intermediate stages to a sustained endpoint. Construction follows three steps: \textbf{(1) Effect Specification:} define the edited region, ordered stages, and terminal state; \textbf{(2) Offline Synthesis:} use the full source timeline to generate aligned targets; \textbf{(3) Quality Screening:} check effect progression, visibility, and preservation of unedited content. The examples in \cref{fig:effect_overview} pair each stage of the edit with the same moment in the source. Across the dataset, the edits affect both subjects and their surroundings.

\subsection{Dataset Characteristics}
\label{sec:dataset_analysis}
We compare \dataset{} with selected public examples in terms of effect progression, subject--environment interaction, and camera motion.

\noindent\textbf{Feature 1: Evolving Effect Trajectories.}
To measure how edits develop over time, we use source--target change masks and optical-flow differences (\cref{fig:data_pairs}). The masks measure the fraction of each frame affected by the edit, while normalized differences between source and target Farneb\"ack flows~\cite{farneback2003} characterize motion changes. We sample edited area uniformly over time, taking the mean of the first three samples as the baseline and the 90th percentile over the clip as the peak. The span is zero if the gain from baseline to peak is below three percentage points or either threshold is never reached. A short span can thus reflect a rapid transition or an edit already present at the start. In panel (a), the edited area in \dataset{} grows from about 6\% to 40.8\% before leveling off. In the public examples, it stays near 25\%. In panel (b), the flow difference for \dataset{} rises early and continues to fluctuate at a higher level, while the curve for the public examples remains relatively flat.

These trends reveal complementary aspects of effect development: the edited region expands and later stabilizes, while motion departs from the source and continues to vary. The intermediate targets capture this gradual development, connecting the initial changes to the final state. By preserving these stages in aligned source--target pairs, \dataset{} provides supervision for where the edit spreads and how motion changes over time.

\begin{featureinsight}
\textcolor{fxInsightTitle}{\textbf{Insight 1.}} Paired trajectories supervise the spatial and motion changes through which an effect develops.
\end{featureinsight}

\begin{figure}[!t]
\centering
\includegraphics[width=0.95\columnwidth]{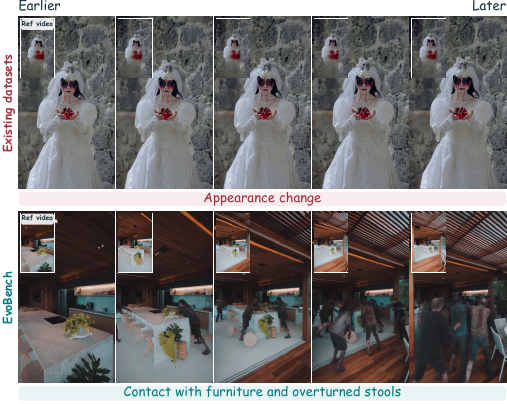}
\caption{\textbf{Subject--Environment Interaction.} Paired targets show coordinated changes to the subject and surrounding elements.}
\label{fig:subject_environment}
\end{figure}

\noindent\textbf{Feature 2: Subject--Environment Interaction.}
In \cref{fig:subject_environment}, the public edit changes the subject's appearance. In the \dataset{} example, contact with the furniture overturns the stools.
\dataset{} includes effects that \emph{coordinate changes to the subject and its environment}. As the subject changes, its contact with nearby objects can alter the surrounding scene. The affected region evolves with the interaction: a secondary object may initially remain unchanged and later become part of the transformation. Aligned source--target pairs expose when and where these changes occur, providing supervision for an evolving edited region while identifying scene content to preserve. This helps the model learn when an edit should extend beyond the subject.

\begin{featureinsight}
\textcolor{fxInsightTitle}{\textbf{Insight 2.}} Joint supervision targets \emph{coherent subject--environment editing}, aligning subject transformations with the surrounding scene response.
\end{featureinsight}

\begin{figure}[!t]
\centering
\includegraphics[width=0.95\columnwidth]{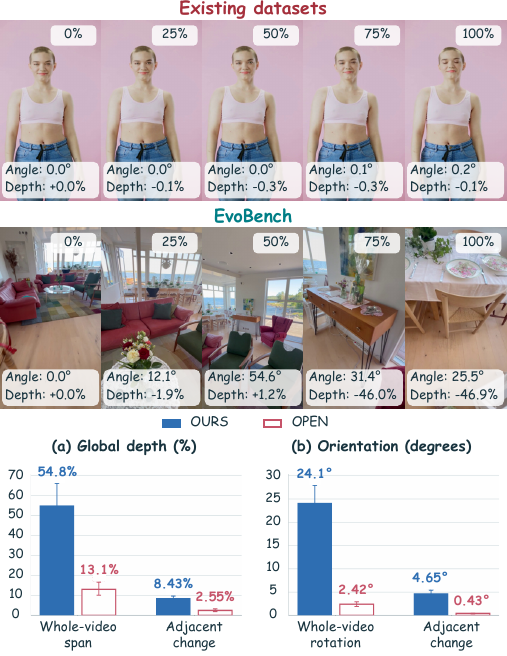}
\caption{\textbf{Source-Viewpoint Variation.} Top: sampled source frames with camera-angle and signed relative-depth changes from the first view. Bottom: depth and rotation statistics over whole clips and between adjacent samples for eight families in \dataset{} (Ours) and the public comparison data (Open).}
\label{fig:laser_views}
\end{figure}

\noindent\textbf{Feature 3: Camera-Viewpoint Diversity.}
We measure viewpoint diversity in the source videos to characterize the observations a streaming V2V model encounters. The analysis covers eight families, with 140 \dataset{} sources and eight public sources. VGGT-$\Omega$~\cite{vggtomega} estimates camera rotation and relative depth variation (\cref{fig:laser_views}).

\begin{figure*}[t]
\centering
\includegraphics[width=1.0\textwidth]{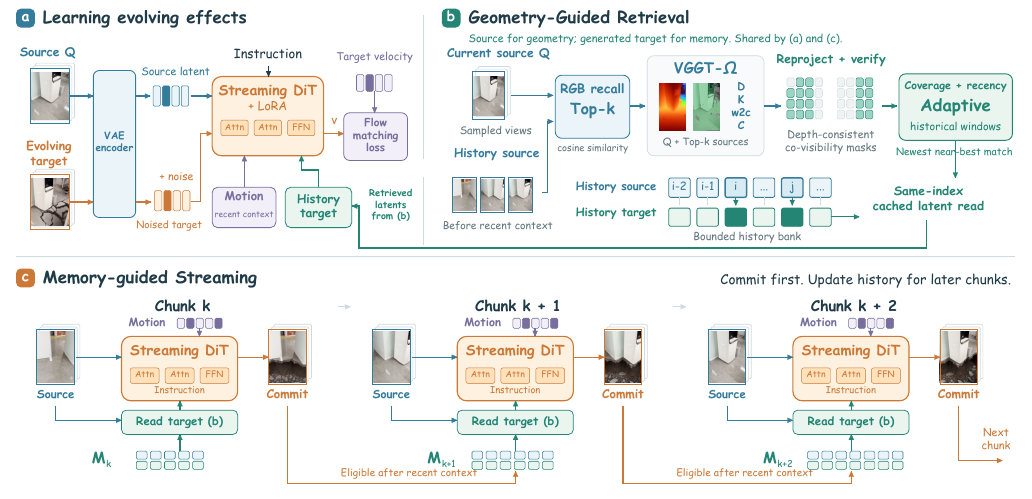}
\caption{\textbf{Training and Inference in \baseline{}.} (a) The VAE encodes \emph{Source Q} as $x_k$ (\emph{Source latent}) and the \emph{Evolving target} as the clean latent $z_k^*$. Adding noise to $z_k^*$ gives $z_{k,\tau}$ (\emph{Noised target}). The DiT predicts the flow velocity at $z_{k,\tau}$ given $x_k$, the instruction, and the history of generated edits. (b) The model matches current views to the \emph{History source} row and reads the generated edit from the same column of \emph{History target}. (c) Each committed output supplies motion context and later becomes eligible for retrieval.}
\label{fig:method}
\end{figure*}
The analyzed \dataset{} sources exhibit \emph{greater viewpoint variation at both scales}. Across whole clips, camera rotation is $24.1^\circ$ in \dataset{} and $2.42^\circ$ in the public sources. The corresponding relative depth spans are 54.8\% and 13.1\%. Between adjacent sampling times, rotation changes are $4.65^\circ$ versus $0.43^\circ$, and relative-depth changes are 8.43\% versus 2.55\%. Between adjacent views, the edit must follow a surface as its projected position or size changes. Over a wider camera turn, the surface may leave the frame. If it reappears, the editor must preserve the changes already established there.
\begin{featureinsight}
\textcolor{fxInsightTitle}{\textbf{Insight 3.}} Linking evolving states to scene surfaces targets \emph{robustness to viewpoint and visibility changes}, supporting consistent continuation when edited regions return to view.
\end{featureinsight}

\section{EvoFX}
\label{sec:method}
The three features of \dataset{} call for a model that develops effects, coordinates scene changes, and retains attained states across viewpoints. We propose \baseline{}, a streaming V2V model for evolving effects with geometry-guided memory. Retrieved historical states complement recent context, guiding continued development and preserving established changes when scene regions return to view.

\subsection{Learning Evolving Effects}
\label{sec:training}
In \cref{fig:method}(a), \emph{Source Q} denotes the current source chunk $Q=X_{I_k}$. The paired \emph{Evolving target} $Y^*_{I_k}$ shows the requested edit over the same frames. A variational autoencoder (VAE) encodes $Q$ as the \emph{Source latent} $x_k$, which conditions the model on the observed scene. The same encoder maps $Y^*_{I_k}$ to the clean target latent $z_k^*$.

At flow time $\tau$, we mix $z_k^*$ with sampled noise along the backbone's interpolation path to form $z_{k,\tau}$ (\emph{Noised target}). The streaming diffusion transformer (DiT) predicts the velocity at $z_{k,\tau}$ given $x_k$, the instruction $d$, and two forms of context from past edits. \emph{Motion} ($h_k$) carries latents from recent outputs. \emph{History target} ($r_k$) supplies the latents that the model retrieves in panel~(b) from previously committed edits. We train the low-rank adaptation (LoRA) weights by minimizing the flow-matching loss~\cite{flowmatching},
\begin{equation}
 \mathcal L_{\mathrm{FM}}=
 \mathbb E\!\left[\left\|
 v_\theta(z_{k,\tau},\tau;x_k,d,h_k,r_k)-v^*_{k,\tau}
 \right\|_2^2\right],
 \label{eq:evofx_training}
\end{equation}
where $v^*_{k,\tau}$ (\emph{Target velocity}) is the velocity of the sampled interpolation path at $\tau$. We average over the sampled chunks, flow times, and noise realizations.
\begin{table*}[!t]
\centering\footnotesize
\caption{\textbf{Visual Evaluation on 80 Tasks.} The eight general criteria assess instruction following (IF), rendering quality (RQ), preservation of edited-subject properties (EP) and unedited regions (EE), plausibility (R), visual integration (AES), temporal stability (TS), and adherence to source motion (SF). Each criterion is scored from 1 to 5. For each output, we sum the eight general scores and the four effect-development scores separately. The overall score combines both subtotals. All entries are means across tasks.}
\label{tab:rubric_eval}
\setlength{\tabcolsep}{1.4pt}
\begin{tabular*}{\textwidth}{@{\extracolsep{\fill}}l*{15}{r}@{}}
\toprule
& \multicolumn{9}{c}{General editing quality} & \multicolumn{5}{c}{Effect development} & \multicolumn{1}{c}{Overall}\\
\cmidrule(lr){2-10}\cmidrule(lr){11-15}\cmidrule(l){16-16}
Model & IF & RQ & EP & EE & R & AES & TS & SF & Total & P & C & H & EC & Subtotal\,/20 & Score\,/60\\
\midrule
SANA-Streaming & 1.2750 & 2.9000 & 3.5750 & 3.4875 & 3.7125 & 3.5250 & 3.1500 & 4.3000 & 25.9250 & 1.2000 & 1.2250 & 1.2250 & 1.8500 & 5.5000 & 31.4250\\
StreamDiffusionV2 14B & 2.6250 & 3.1125 & 1.8625 & 1.6000 & 2.9125 & 3.1750 & 2.9750 & 2.1000 & 20.3625 & 1.2500 & 3.5375 & 3.3500 & 4.3000 & 12.4375 & 32.8000\\
StreamEdit (SF) & 1.4500 & 3.4875 & 3.7500 & 3.6625 & \textbf{3.8125} & 3.8625 & 3.5125 & 4.2500 & 27.7875 & 1.0875 & 1.4625 & 1.3500 & 2.0875 & 5.9875 & 33.7750\\
Krea Realtime 14B & 2.6250 & 3.4125 & 2.7125 & 2.3125 & 2.7250 & 3.2125 & 3.0750 & 3.3000 & 23.3750 & 1.8375 & 2.9000 & 2.5625 & 4.4375 & 11.7375 & 35.1125\\
JoyAI & 3.2750 & 3.4250 & 4.0125 & 3.9250 & 3.1000 & 3.2875 & 3.3750 & 4.6750 & 29.0750 & 1.7625 & 3.4125 & 3.3000 & 4.5625 & 13.0375 & 42.1125\\
\midrule
\textbf{Ours} & \textbf{4.2000} & \textbf{4.1250} & \textbf{4.4500} & \textbf{4.7375} & 3.6625 & \textbf{3.9250} & \textbf{4.1500} & \textbf{4.7875} & \textbf{34.0375} & \textbf{3.8250} & \textbf{4.3500} & \textbf{4.3125} & \textbf{4.9375} & \textbf{17.4250} & \textbf{51.4625}\\
\bottomrule
\end{tabular*}
\end{table*}
\begin{table}[!t]
\centering\footnotesize
\caption{\textbf{VEFX-Reward-32B.} Mean scores for instruction following (IF), rendering quality (RQ), and edit exclusivity (EE).}
\label{tab:machine_eval}
\setlength{\tabcolsep}{2pt}
\begin{tabular*}{\columnwidth}{@{\extracolsep{\fill}}lrrrr@{}}
\toprule
Model & IF & RQ & EE & Sum / 12\\
\midrule
SANA-Streaming & 1.1673 & 2.3383 & 2.5850 & 6.0906\\
StreamDiffusionV2 14B & 1.8377 & 2.7257 & 1.5668 & 6.1301\\
Krea Realtime 14B & 2.2778 & 2.6704 & 1.8196 & 6.7678\\
StreamEdit (SF) & 1.4031 & 2.8973 & 2.7005 & 7.0009\\
JoyAI & 2.9764 & 3.2224 & 3.2444 & 9.4431\\
\midrule
\textbf{Ours} & \textbf{3.3346} & \textbf{3.3866} & \textbf{3.2966} & \textbf{10.0178}\\
\bottomrule
\end{tabular*}
\end{table}

\subsection{Geometry-Guided Retrieval}
\label{sec:retrieval}
StreamV2V reuses features from past frames to maintain temporal consistency~\cite{streamv2v}. In an evolving edit, the same surface may look different on each visit. We therefore match views in the original source video and retrieve the generated edit state associated with each match.

For \emph{RGB recall} in \cref{fig:method}(b), we sample three views $\mathcal V_k$ from the current source chunk $Q$. Each column $i$ of the bounded history bank $\mathcal M_k$ holds a historical window preceding the recent context. Its \emph{History source} entry $F_i$ contains up to three unedited reference views, and its \emph{History target} entry $\ell_i$ is the latent of the edit generated for that window. We rank up to 96 windows by the cosine similarity between the mean RGB descriptors of $\mathcal V_k$ and $F_i$, then use source geometry to verify the highest-ranked windows.

\noindent\textbf{Reproject + Verify.}
Two stretches of corridor can look alike. To test whether the same surfaces are visible in both views, VGGT-$\Omega$~\cite{vggtomega} jointly estimates optical-axis depth $D$, depth confidence $C$, camera intrinsics $K$, and world-to-camera transforms $W$ (labeled \emph{w2c} in the figure) for the query and shortlisted source views. For a query pixel $p=(u,v)$ in view $a$, let $\tilde p=(u,v,1)^\top$. Its projection into historical view $b$ is
\begin{equation}
 \begin{aligned}
 P_a &= D_a(p) K_a^{-1}\tilde p,\\
 P_b &= R_{ba}P_a+t_{ba},\qquad p_b=\pi(K_bP_b),
 \end{aligned}
 \label{eq:memory_reprojection}
\end{equation}
where $(R_{ba},t_{ba})$ comes from $W_bW_a^{-1}$ and $\pi$ divides by the homogeneous depth coordinate. We sample query sites on a stride-four grid. A site is reliable if its depth is finite and positive and its confidence is finite and at least the tenth percentile for its frame. The co-visibility mask $M_{ab}$ retains reliable sites that project in front of the historical camera and inside its image. The projected site must also be reliable, and the historical depth must agree with the projected depth within a relative tolerance of 0.10. This test helps reject matches to occluded surfaces.

\noindent\textbf{Coverage + Recency.}
\label{sec:memory_update}
Coverage measures the fraction of reliable sites in a current source view that were also visible in a historical window. For query view $a$ and window $i$, the union $M_{ai}=\bigcup_{b\in F_i}M_{ab}$ counts each matched site once across the historical frames. Let $n_{ai}$ be the largest number of reliable sites in $a$ across these comparisons. We compute the coverage $o_{ai}$ in each view, its mean $\bar o_i$ across the three views, and its minimum $m_i$ as follows:
\begin{equation}
 o_{ai}=\frac{|M_{ai}|}{n_{ai}},\quad
 \bar o_i=\frac{1}{|\mathcal V_k|}\sum_{a\in\mathcal V_k}o_{ai},\quad
 m_i=\min_{a\in\mathcal V_k}o_{ai}.
 \label{eq:coverage}
\end{equation}
A view with no reliable sites has zero coverage.

A window qualifies if its mean coverage is at least 50\% and its reliable-site count $n_{ai}$ is at least half the number of sampled grid sites in every query view. If none qualifies, we retrieve no historical latent. Otherwise, we select the most recent window whose mean coverage is within five percentage points of the highest qualifying mean. When several windows cover similar surfaces, this rule favors the one that records the most recent state of the edit.

At inference, each selected window supplies one latent as an attention sink. We use the initial window alone if its worst-view coverage $m_i$ reaches 90\%. Otherwise, we check whether another single window meets this threshold. If none does, we evaluate pairs by taking the union of their masks in each view. The best pair replaces the initial window only if it increases mean coverage by at least three percentage points without lowering the minimum coverage across views.

The highlighted columns $i$ and $j$ in \cref{fig:method}(b) illustrate a two-window selection. Each selected source index points to the generated edit directly below it in \emph{History target}.

\begin{figure*}[!t]
\centering
\includegraphics[width=0.94\textwidth]{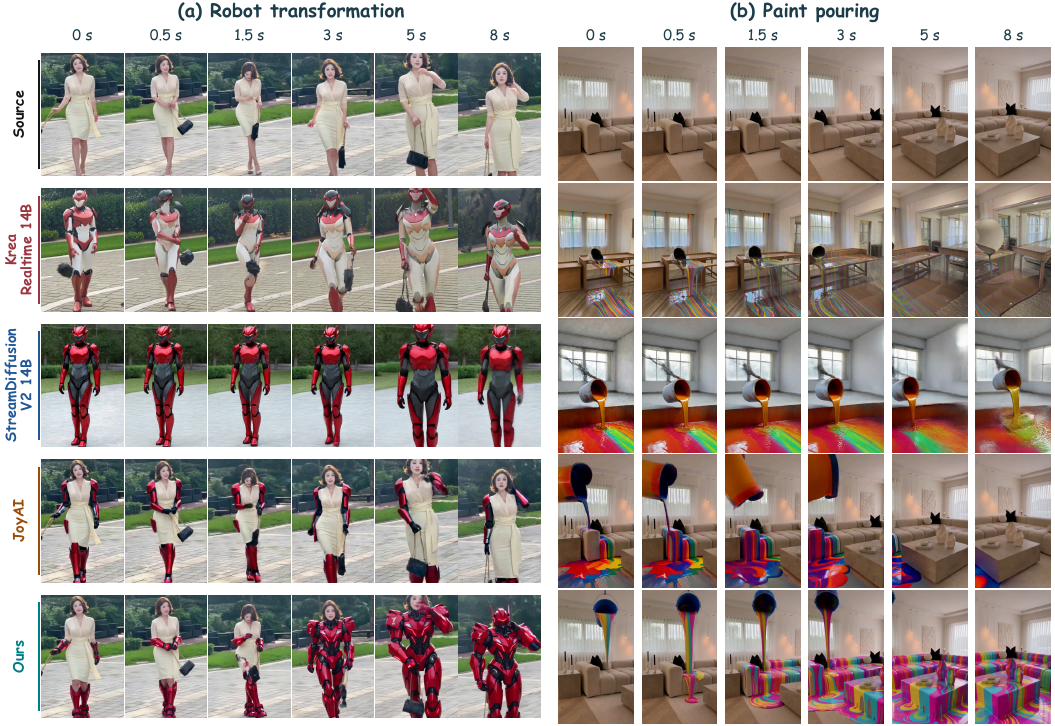}
\caption{\textbf{Robot Transformation and Paint Pouring.} Each panel shows the source and four models at matched times. \emph{Ours} uses geometry-guided memory. The frames show armor extending from the limbs to the torso and paint spreading across the furniture after initial contact.}
\label{fig:qualitative}
\end{figure*}
\subsection{Memory-Guided Streaming}
\label{sec:streaming_inference}
Let $S_k$ denote the indices selected in panel~(b) for chunk $k$. The \emph{Read target} step in \cref{fig:method}(c) supplies the DiT with the corresponding cached edit latents,
\begin{equation}
 r_k=(\ell_i)_{i\in S_k}, \qquad (F_i,\ell_i)\in\mathcal M_k .
 \label{eq:history_target_read}
\end{equation}
At each denoising step, the streaming DiT attends to recently generated latents (\emph{Motion}) and, when available, to the retrieved latents $r_k$. The retrieved latents serve as \emph{dynamic sinks} in attention. The current source views determine which latents are retrieved and how many (up to two). Both forms of context start empty. When a later chunk has no match, the DiT uses the current source and instruction together with the recent edits in Motion.

\begin{figure*}[!t]
\centering
\includegraphics[width=0.93\textwidth]{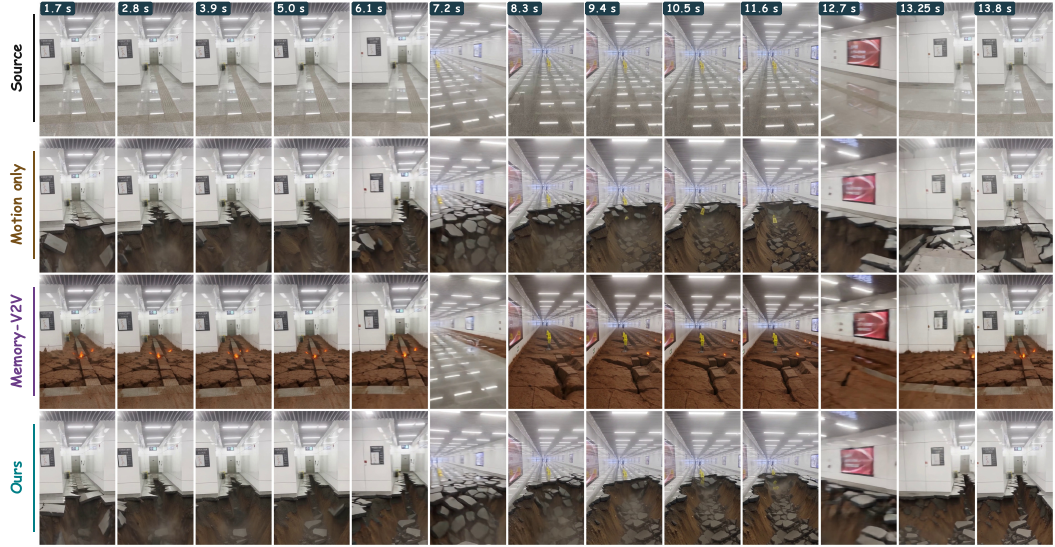}
\caption{\textbf{Floor Collapse During a Camera Revisit.} The camera faces the same doorway at 3.9 and 13.8 seconds. Below the source, \emph{Motion only} uses recent context, \emph{Memory-V2V}~\cite{memoryv2v} is our reproduction, and \emph{Ours} uses both Motion and the retrieved History target.}
\label{fig:memory_revisit}
\end{figure*}

In \cref{fig:memory_revisit}, the camera turns away from the doorway and returns at 13.8 seconds. Motion provides recent views from the turn. A source view of the doorway serves as the spatial reference. The cached edit at that index records where the floor had already collapsed. In the \emph{Ours} row, a narrow gap extends toward the door at 3.9 seconds. During a hold, the gap should persist when the camera returns. If the collapse continues out of view, the model must infer how it has progressed from the last observed state. After denoising, the model decodes and commits the output frames. Their latents enter Motion as recent context. Once a latent leaves that context, the model can retrieve it from the history bank using the source views from the same window.

\section{Experiments}
\label{sec:experiments}

\subsection{Experimental Setup}
\label{sec:experimental_setup}
\noindent\textbf{Implementation Details.}
We build \baseline{} on LTX-2.5~\cite{ltx25} and train it on an NVIDIA H200 GPU cluster. We pretrain with teacher forcing on 20,000 source--target video pairs from conventional V2V datasets, then fine-tune on \dataset{}. Finally, we apply distribution matching distillation (DMD)~\cite{dmd} to reduce the number of denoising steps.

\noindent\textbf{Evaluation Data and Metrics.}
Before running any model, we selected five videos per family from public footage and our own recordings and paired each with an instruction. We evaluated all six models on the same 80 tasks (480 outputs), giving each family equal weight. VEFX-Reward-32B~\cite{vefxbench} scores instruction following, rendering quality, and edit exclusivity from the source, instruction, and output.

\noindent\textbf{Compared Methods.}
We compare \baseline{} with JoyAI-Video-Edit~\cite{joyaiedit}, Krea Realtime 14B~\cite{krearealtime}, StreamDiffusionV2 14B~\cite{streamdiffusionv2}, SANA-Streaming~\cite{sanastreaming}, and the self-forcing (SF) variant of StreamEdit~\cite{streamedit}.

\noindent\textbf{Visual Evaluation.}
VEFX-Reward scores the whole clip. To distinguish armor that assembles in stages from a suit present throughout, raters scored eight general-quality and four effect-development criteria (\cref{tab:rubric_eval}).

\emph{Ordered progression} (P) scores the sequence of intermediate stages. \emph{Endpoint completion} (C) requires reaching the intended state and holding it for a minimum duration. \emph{Terminal hold} (H) scores persistence in the final window. \emph{Effect continuity} (EC) penalizes unrequested regressions or restarts, including on revisits. With model identities hidden, one group of project team members scored all 480 outputs and another reviewed every item. We kept the initial score for differences of at most one point and resolved larger disagreements by consensus. Each output received twelve integer scores from 1 to 5. We report mean item scores, subtotals, and totals over the 80 tasks.

\subsection{Quantitative Comparison}
\label{sec:system_eval}

On the 80 tasks, \baseline{} scores 10.02/12 on VEFX-Reward and 51.46/60 in the visual evaluation, followed by JoyAI at 9.44/12 and 42.11/60 (\cref{tab:machine_eval,tab:rubric_eval}). Across the four equally weighted effect-development criteria, \baseline{} scores 17.43/20 and JoyAI 13.04/20.

Ordered progression gives \baseline{} its widest lead among the four process criteria (3.83/5 versus 1.84/5 for Krea, the best baseline). StreamDiffusionV2 leads the baselines in endpoint completion (3.54/5) but averages only 1.25/5 for ordered progression. Hold and continuity cover both continuously visible edits and camera revisits (\cref{fig:memory_revisit}).

\subsection{Qualitative Comparison}
\label{sec:qualitative_eval}
\noindent\textbf{Effect Development Across Models.} In \cref{fig:qualitative}, StreamDiffusionV2 shows the full red suit in the first frame. In \baseline{}'s output, armor first covers the forearms and shins. The chest plate forms by 3 seconds and remains visible in the last two views. In the paint sequence, both JoyAI and \baseline{} show paint reaching the sofa. After the camera pans right, most of JoyAI's visible paint lies at the left edge of the 8-second frame. At 5 and 8 seconds, paint in \baseline{}'s output remains on the sofa cushions and coffee table as the furniture shifts within the frame.

\noindent\textbf{Memory Configurations on the Same Revisit.}
\Cref{fig:memory_revisit} compares the floor near the same doorway at 3.9 and 13.8 seconds. All three edits retain visible damage. With Motion alone, large slabs cover much of the opening on return. With geometry-guided retrieval, a narrow gap extends toward the door on both visits. Our Memory-V2V reproduction shows brown ground and glowing fissures on both visits.

See the supplement for more qualitative results.

\subsection{Discussion and Limitations}
\label{sec:limitations}
Project team members rated five videos per family with model identities hidden. The corridor example leaves open how well retrieval generalizes to other scenes. A correct surface match still retrieves the edit as it appeared in the selected window. If the effect continues off screen, the model must infer its progress when the camera returns. Occlusions or artifacts in a synthesized training target can also hide stages between onset and completion.

\section{Conclusion}
\label{sec:conclusion}
We introduced \dataset{}, covering evolving trajectories, subject--environment interactions, and diverse camera viewpoints. \baseline{} stores successive edit states and retrieves them using source geometry. Across 80 family-balanced tasks, it ranks first among six streaming V2V models on VEFX-Reward and in our internal visual evaluation. Of the four process criteria, ordered progression shows the widest margin over the strongest competing score.

\section*{LLM Usage Statement}
LLMs assisted with writing revision, code for diagrams, literature searches, citation checks, and preliminary task and method design. The authors take responsibility for the scientific content and for \mbox{validating the final manuscript}.

\clearpage
\maketitlesupplementary
\appendix
\setcounter{figure}{0}
\setcounter{table}{0}
\setcounter{equation}{0}
\renewcommand{\thefigure}{S\arabic{figure}}
\renewcommand{\thetable}{S\arabic{table}}
\renewcommand{\theequation}{S\arabic{equation}}

\begingroup
\setlength{\fboxsep}{5pt}
\noindent\fcolorbox{cvprblue!65}{cvprblue!4}{%
\parbox{\dimexpr\columnwidth-2\fboxsep-2\fboxrule\relax}{%
\centering
\textbf{Video demonstrations}\\
\small\projectpagelink}}
\par\endgroup
\vspace{5pt}

\noindent\textbf{Outline.}
\begin{itemize}[leftmargin=*,nosep,topsep=2pt]
\item \hyperref[sec:supp_training]{Training details (Appendix~\ref*{sec:supp_training}).}
\item \hyperref[sec:supp_nonrevisit]{Effect development without camera revisits (Appendix~\ref*{sec:supp_nonrevisit}).}
\item \hyperref[sec:supp_revisit]{Camera revisits and long-term memory (Appendix~\ref*{sec:supp_revisit}).}
\item \hyperref[sec:supp_video]{Video gallery and viewing instructions (Appendix~\ref*{sec:supp_video}).}
\end{itemize}

\noindent\textbf{Comparison settings.}
In sources \emph{without a camera revisit}, comparisons with five public video editors show how an effect develops while the subject or camera moves. In sources with an \emph{$A\!\rightarrow\!B\!\rightarrow\!A$ camera revisit}, comparisons between memory configurations examine whether an earlier edit is retained when its scene region returns to view.

\noindent\textbf{Inference setting.}
The \baseline{} images and videos shown here use \textbf{eight denoising steps per chunk}, with classifier-free guidance (CFG) set to 1. The 16 examples in \cref{sec:supp_nonrevisit} use the checkpoint at step 9,500 and random seed 42. These are outputs of the complete editor with geometry-guided memory enabled.

\section{Training Details}
\label{sec:supp_training}

\subsection{Editing Pretraining}
Starting from LTX-2.5 Dev~\cite{ltx25}, we train on single-frame image-to-image pairs, then video-to-video (V2V) pairs with lengths sampled from 9 to 97 frames, and finally on in-house V2V pairs. The model conditions on clean source latents and a text editing instruction. We add noise to the target latents and compute the flow-matching loss over target tokens. We freeze the backbone, VAE, and text encoder and train rank-128 attention LoRA adapters in BF16. We use AdamW with a constant learning rate of $5\times10^{-5}$ and an exponential moving average decay of 0.999. The 64-GPU configuration allocates 10,000, 25,000, and 1,000 optimizer steps to these three stages, respectively.

\subsection{Streaming Adaptation}
After trimming the lead-in, we extract aligned 49-frame clips at 24 fps from each source--target video pair. Clip starts are evenly spaced across the trimmed sequence. Adjacent clips may overlap, and the final clip ends at the last frame. Each training update gives equal weight to the first chunk and one later window from the same clip. The first chunk covers the first 17 video frames and predicts three latent frames without history. The later window uses two motion latents immediately followed by two target latents, with at most two retrieved historical edited latents.

\noindent\textbf{Training memory.}
We select memory offline. RGB descriptors shortlist the six most similar earlier source windows; VGGT-$\Omega$~\cite{vggtomega} depth and camera poses are then used to check their geometric overlap. The selected source window identifies the corresponding latent in the ground-truth edited video. Thus, retrieved history during training comes from the target video. At inference, the history bank instead stores committed model outputs, and the retrieval rule in the main paper can select up to two historical windows.

\noindent\textbf{Losses and optimization.}
For later chunks, the flow-matching terms with and without motion denoising have weights 1.0 and 0.4, respectively. A velocity consistency term with weight 1.0 compares spatially pooled predictions under shared target noise. Gradients are stopped on the prediction with motion denoising. We train rank-128 attention LoRA adapters in BF16 on eight GPUs, with one clip pair per GPU and AdamW at a learning rate of $5\times10^{-5}$.

\subsection{Few-Step Distillation}
We train a separate adapter with DMD2~\cite{dmd2} on full clips. An LTX-2.5 backbone merged with a pretrained V2V editing adapter provides the frozen real-score model. A text-to-video Turbo adapter initializes the generator LoRA. The generator is updated using the difference between real and learned fake scores evaluated on the same noisy generated latents. The fake-score model learns from generator outputs using flow matching.

We train on 64 H200 GPUs in BF16 using AdamW, with learning rates of $10^{-6}$ for the generator and $2\times10^{-7}$ for the fake-score model. We update the generator once every five fake-score updates. The teacher uses CFG 5 and spatiotemporal skip guidance 1. The demonstrations use eight denoising steps per chunk with CFG 1.

\onecolumn
\section{Effect Development Without Camera Revisits}
\label{sec:supp_nonrevisit}
\begin{figure}[!ht]
\centering
\includegraphics[width=\textwidth,height=0.76\textheight,keepaspectratio]{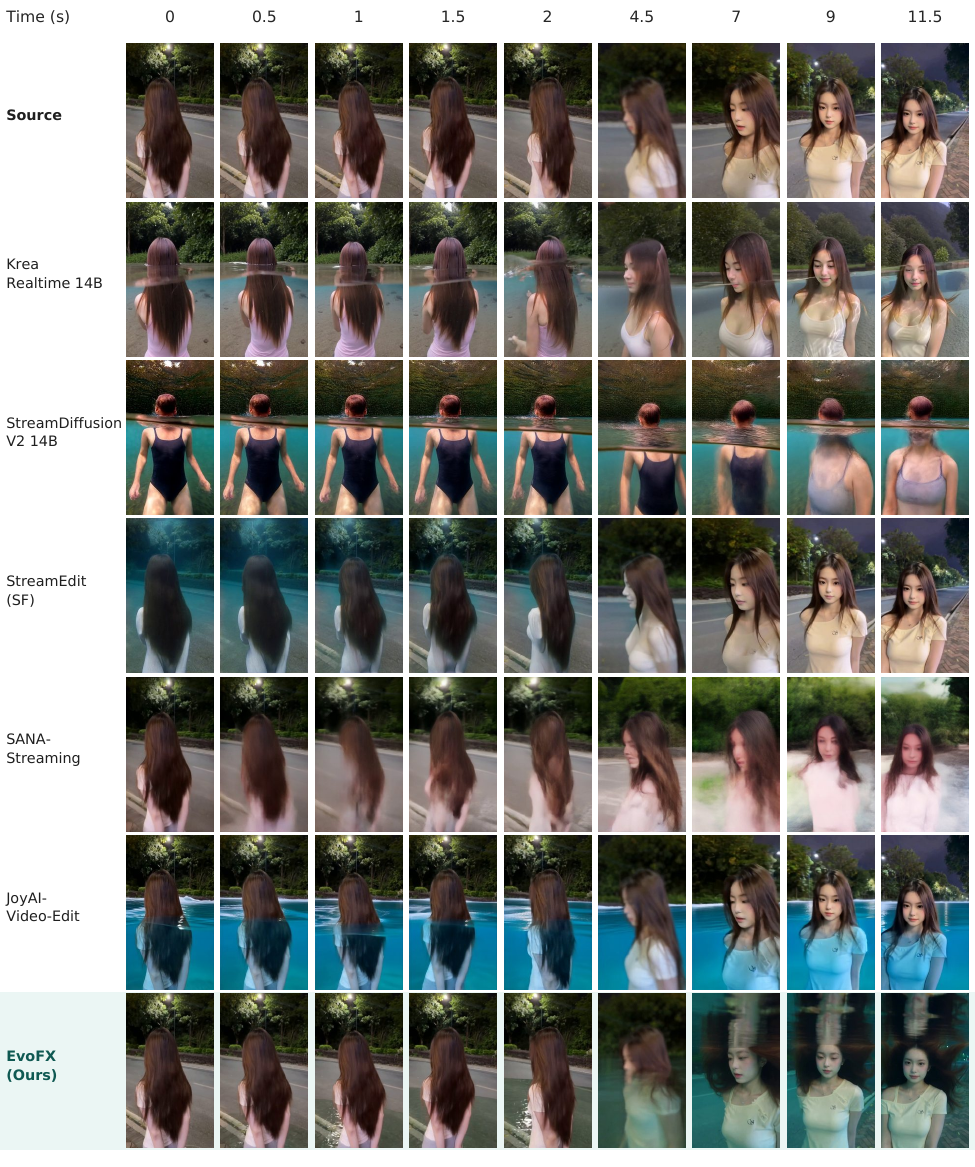}
\caption{\textbf{Progressive submersion.} In \baseline{}, water first appears at the bottom of the view, reaches the torso by 4.5\,s, and covers the face at 7--11.5\,s; the later frames also show hair floating around the head. Krea and JoyAI already show water around the shoulders in the first sample. StreamEdit gives the early frames a blue underwater appearance, but its later frames approach the source appearance.}
\label{fig:supp_water}
\end{figure}

\begin{figure}[p]
\centering
\includegraphics[width=\textwidth,height=0.82\textheight,keepaspectratio]{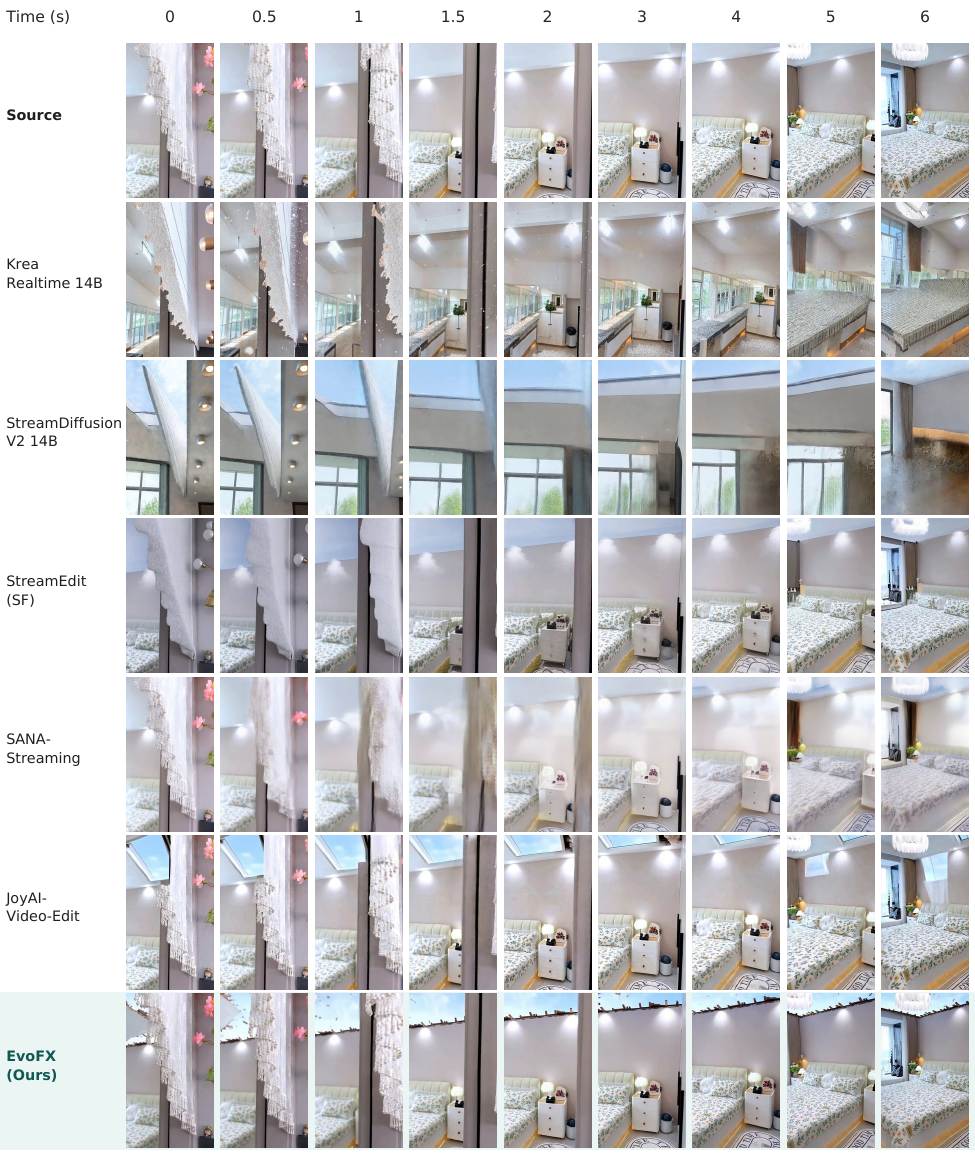}
\caption{\textbf{Roof lift-off.} \baseline{} begins with a partially opened roof. Fragments lift away over the next samples, exposing a broad area of sky by 1.5\,s. The bed and bedside furniture remain visible as the camera moves beneath the opening. JoyAI also opens the ceiling early, but the opening is absent from its 3--4\,s samples. SANA-Streaming largely retains the original ceiling throughout the displayed sequence.}
\label{fig:supp_roof}
\end{figure}

\begin{figure}[p]
\centering
\includegraphics[width=\textwidth,height=0.82\textheight,keepaspectratio]{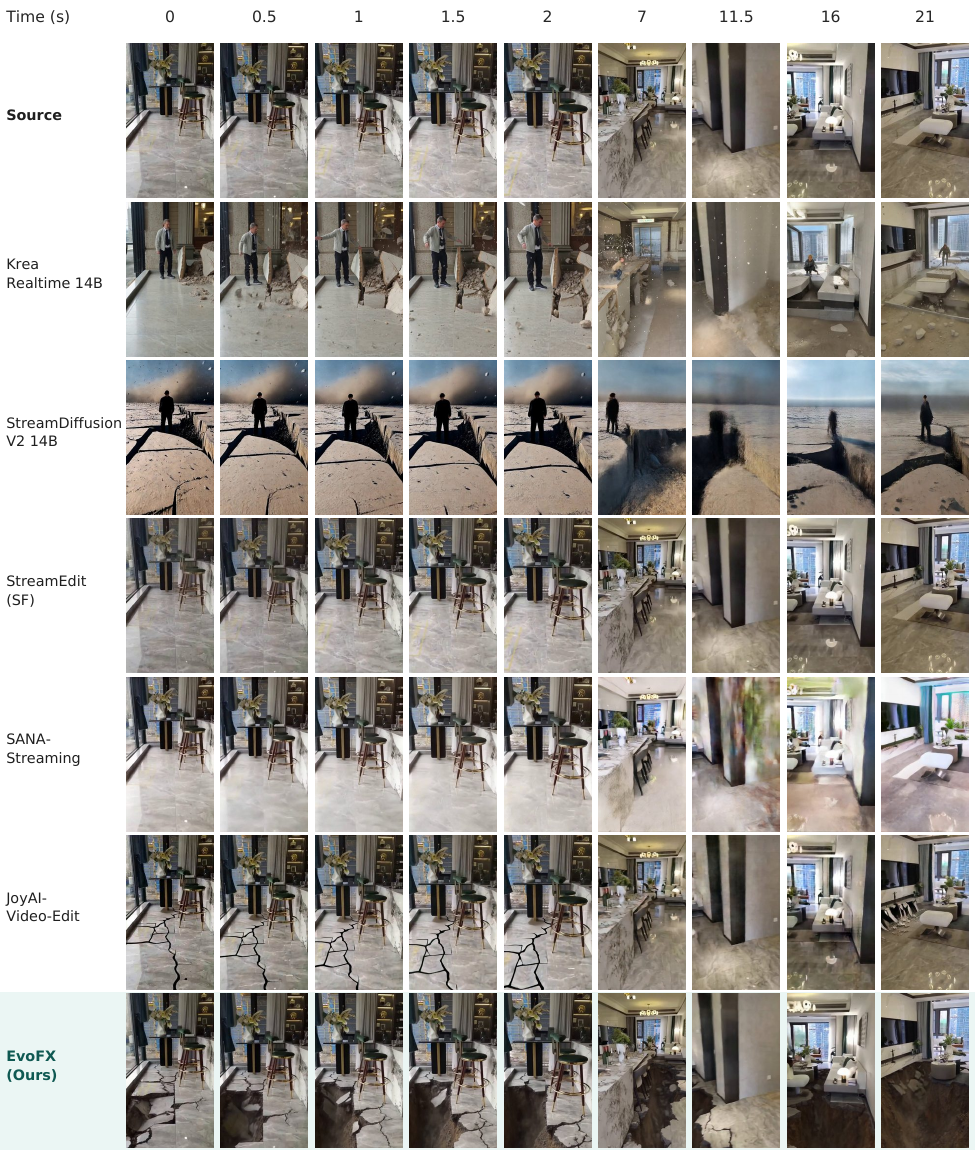}
\caption{\textbf{Floor collapse.} In \baseline{}, the initial cracks and small opening widen into a deep break during the first 2\,s. Collapsed floor regions remain visible around the kitchen island at 7\,s and near the living-room furniture at 16--21\,s as the camera reveals more of the apartment. JoyAI shows early cracks, but largely intact flooring in several later samples. StreamEdit and SANA-Streaming mostly retain the source floor.}
\label{fig:supp_taxian}
\end{figure}

\begin{figure}[p]
\centering
\includegraphics[width=\textwidth,height=0.82\textheight,keepaspectratio]{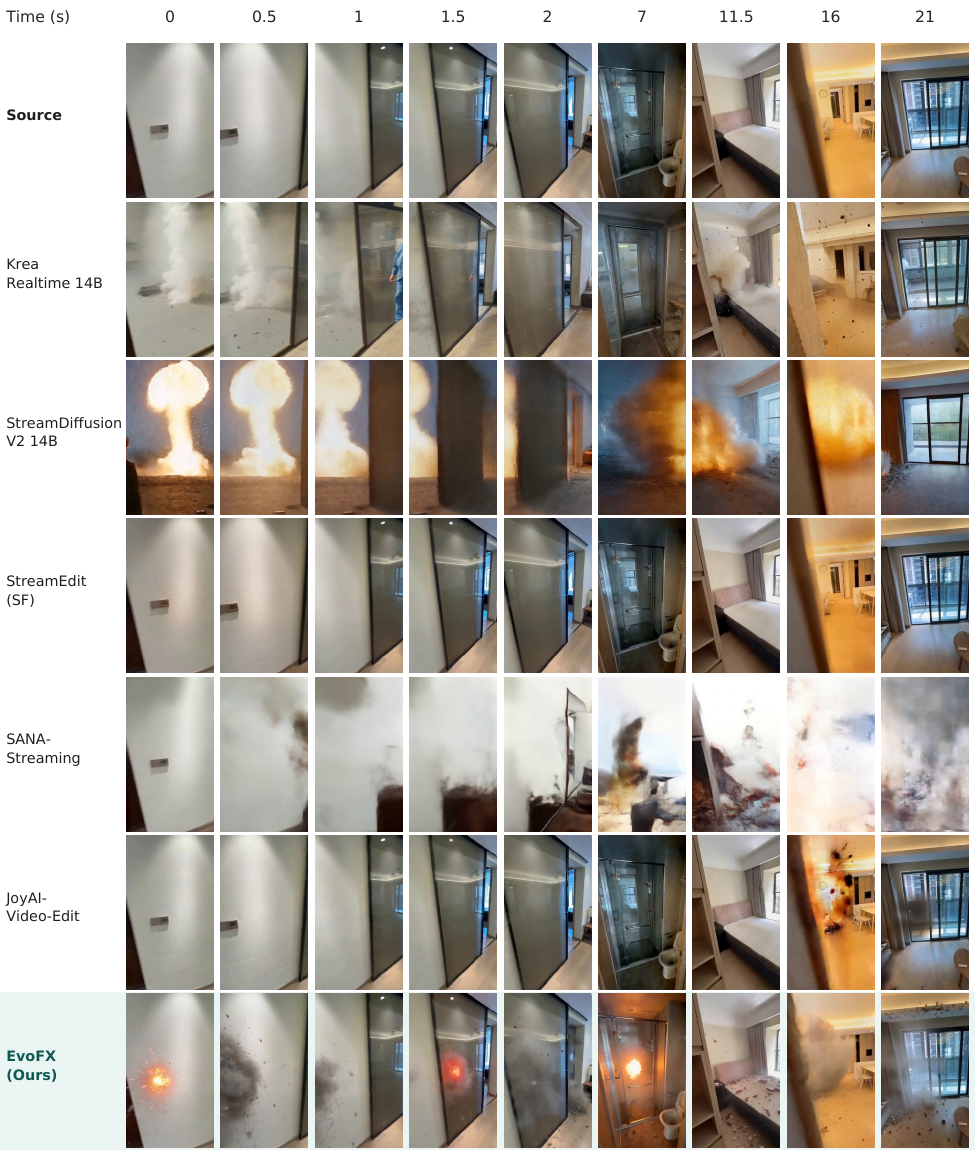}
\caption{\textbf{Apartment explosions.} \baseline{} shows a small initial spark, smoke at 0.5\,s, and a bright flash behind the glass at 1.5\,s. Fire is visible at 7\,s, followed by debris on the bed at 11.5\,s and on the floor at 21\,s. StreamDiffusionV2 already shows a large fire in the first sample. JoyAI produces a visible burst at 16\,s, while its earlier samples remain close to the source.}
\label{fig:supp_attack}
\end{figure}

\begin{figure}[p]
\centering
\includegraphics[width=\textwidth,height=0.82\textheight,keepaspectratio]{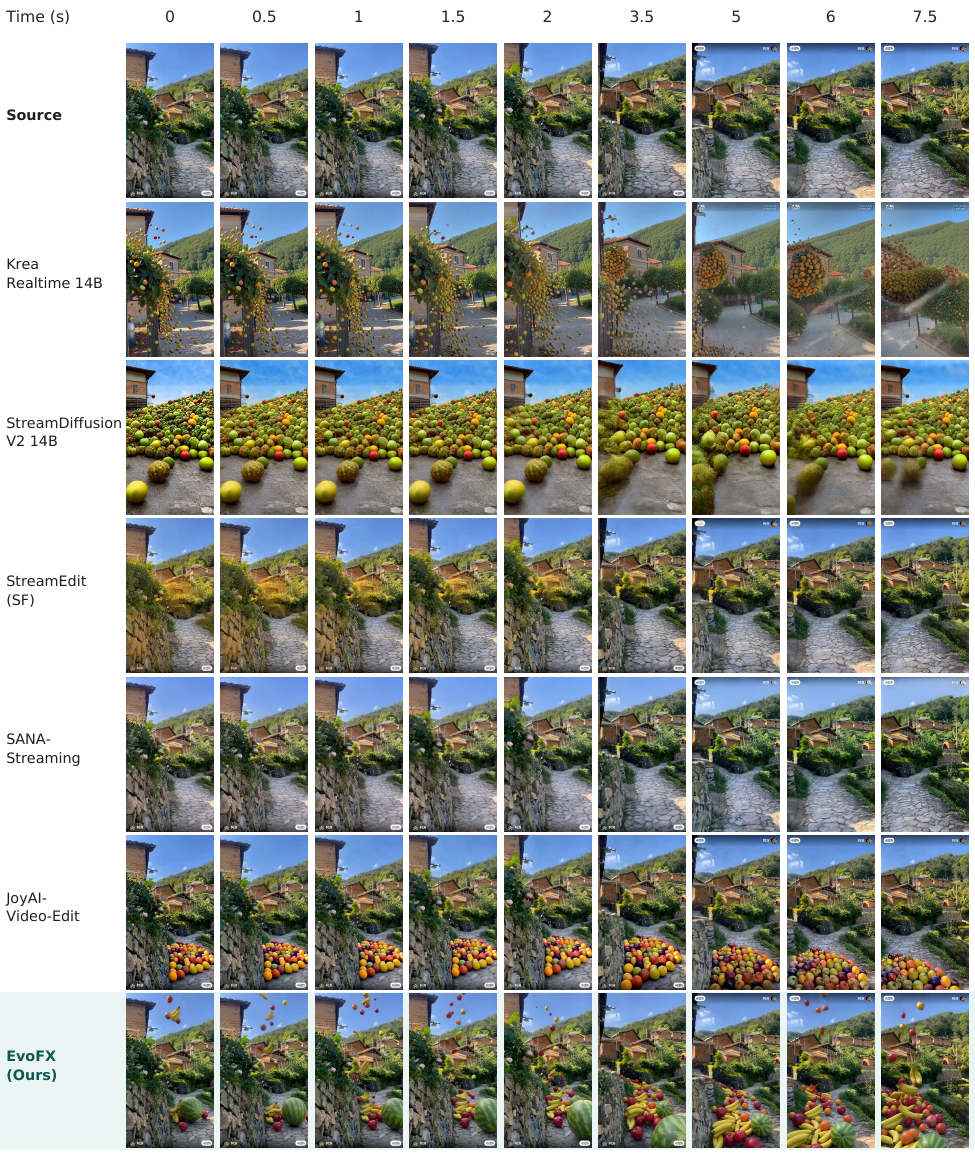}
\caption{\textbf{Falling fruit.} \baseline{} shows airborne fruit above the path in the early samples, followed by a growing foreground pile that covers more of the path at 2--7.5\,s. The surrounding roofs remain recognizable. JoyAI also produces a fruit pile, already resting on the ground in its first sample. StreamDiffusionV2 starts with a dense mound of fruit filling much of the view, whereas the path remains largely clear in SANA-Streaming.}
\label{fig:supp_fruit}
\end{figure}

\begin{figure}[p]
\centering
\includegraphics[width=\textwidth,height=0.82\textheight,keepaspectratio]{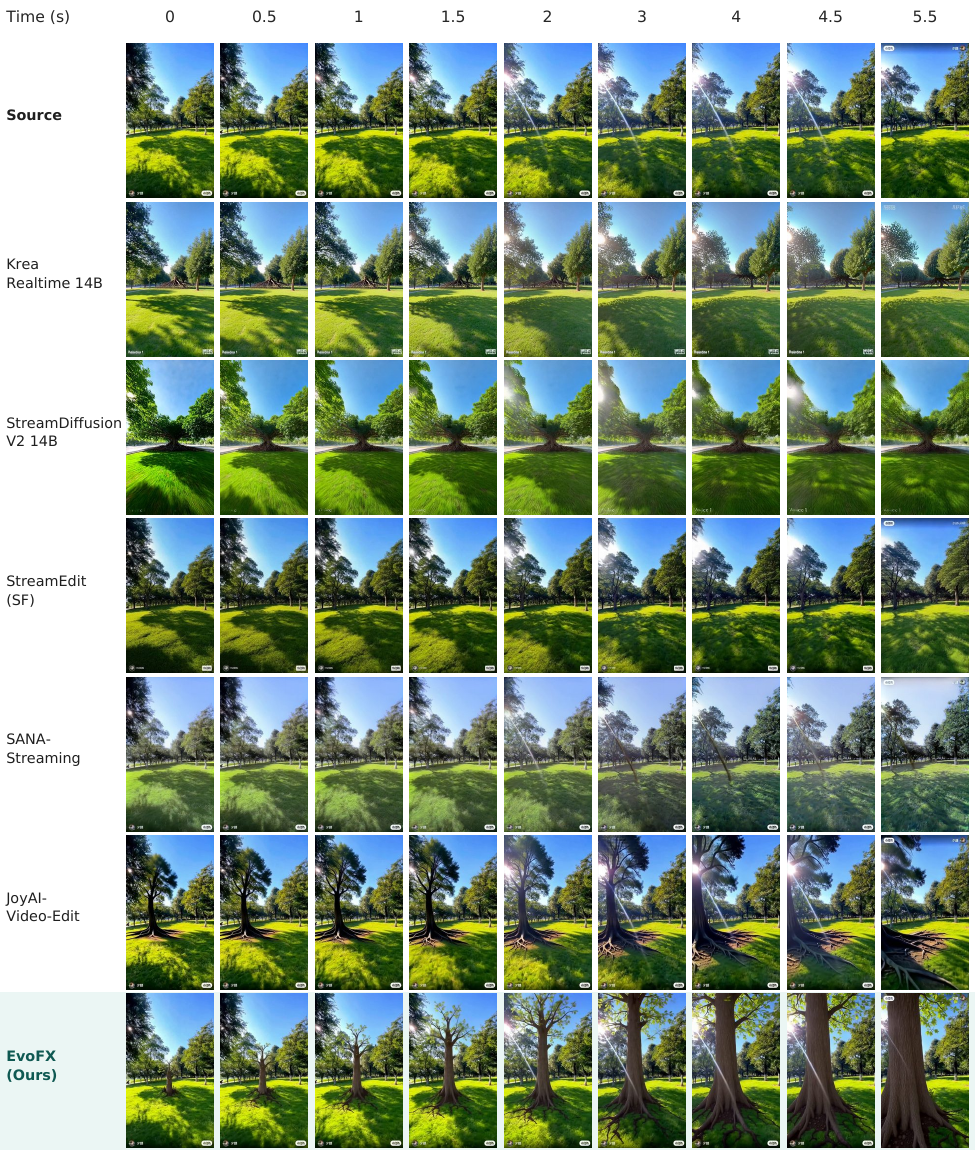}
\caption{\textbf{Tree growth.} \baseline{} shows a stump in the first sample, sparse branches at 0.5--1\,s, and foliage at 1.5--2\,s. The later views reveal a thick trunk and exposed roots as the camera approaches. JoyAI and StreamDiffusionV2 already show mature trees at 0\,s. StreamEdit and SANA-Streaming largely preserve the source clearing without adding the requested tree in the displayed frames.}
\label{fig:supp_tree}
\end{figure}

\begin{figure}[p]
\centering
\includegraphics[width=\textwidth,height=0.82\textheight,keepaspectratio]{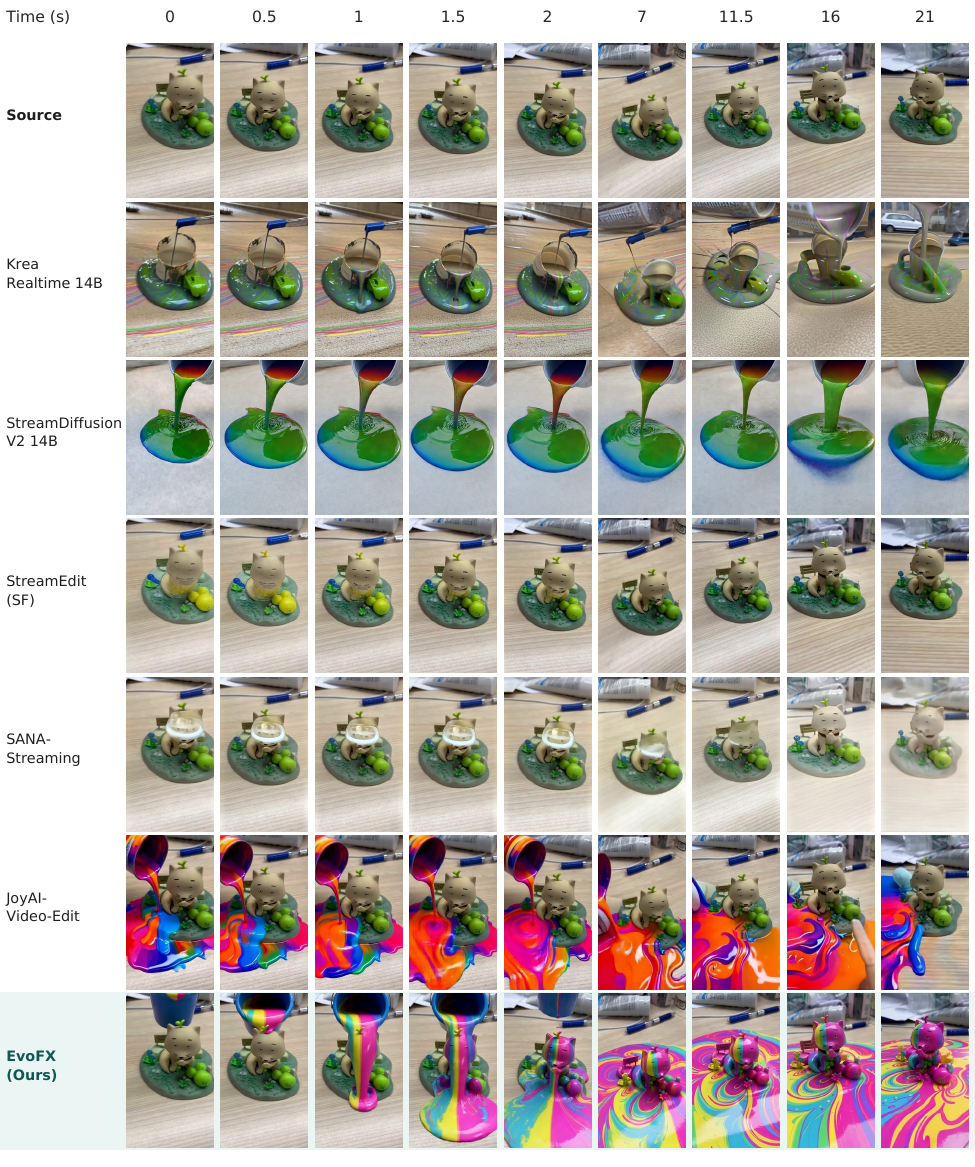}
\caption{\textbf{Flowing paint.} In \baseline{}, paint reaches the figurine's head at 0.5\,s, coats its face and body over the next second, and spreads onto the tabletop at 1.5--2\,s. Both the coated figurine and the surrounding puddle are visible in the later views at 7--21\,s. JoyAI creates a colorful puddle around the figurine, but much of the figurine retains its original beige surface. Krea replaces the figurine with a cup-like object.}
\label{fig:supp_youqi}
\end{figure}

\begin{figure}[p]
\centering
\includegraphics[width=\textwidth,height=0.82\textheight,keepaspectratio]{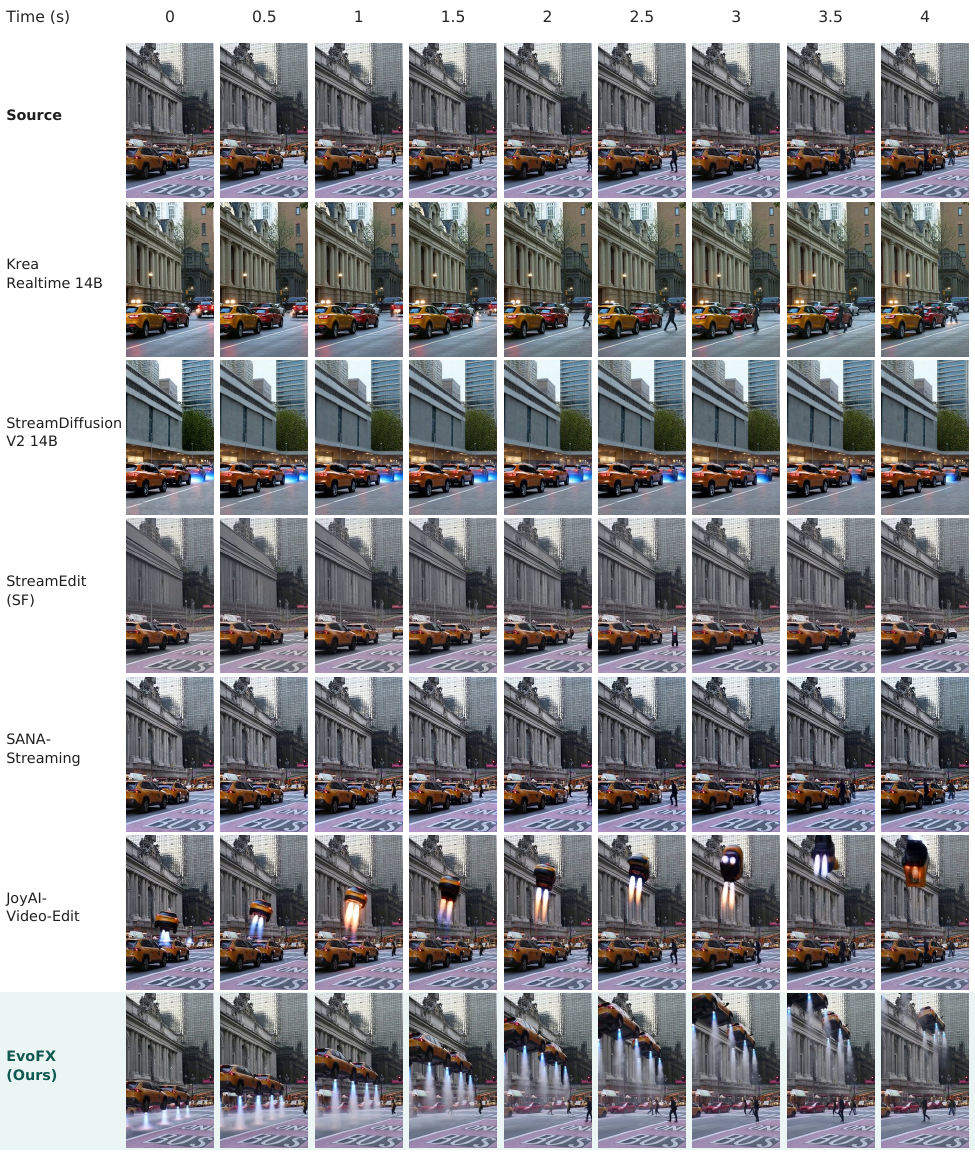}
\caption{\textbf{Jet-powered takeoff.} \baseline{} adds downward blue jets to the two foreground taxis. They rise above the road over 0.5--2\,s, leaving a visible gap beneath them by 3--4\,s. JoyAI also depicts takeoff, with an ascending vehicle above the original taxis, which remain on the road. The foreground vehicles stay road-bound in StreamEdit and SANA-Streaming.}
\label{fig:supp_flying_car}
\end{figure}

\begin{figure}[p]
\centering
\includegraphics[width=\textwidth,height=0.82\textheight,keepaspectratio]{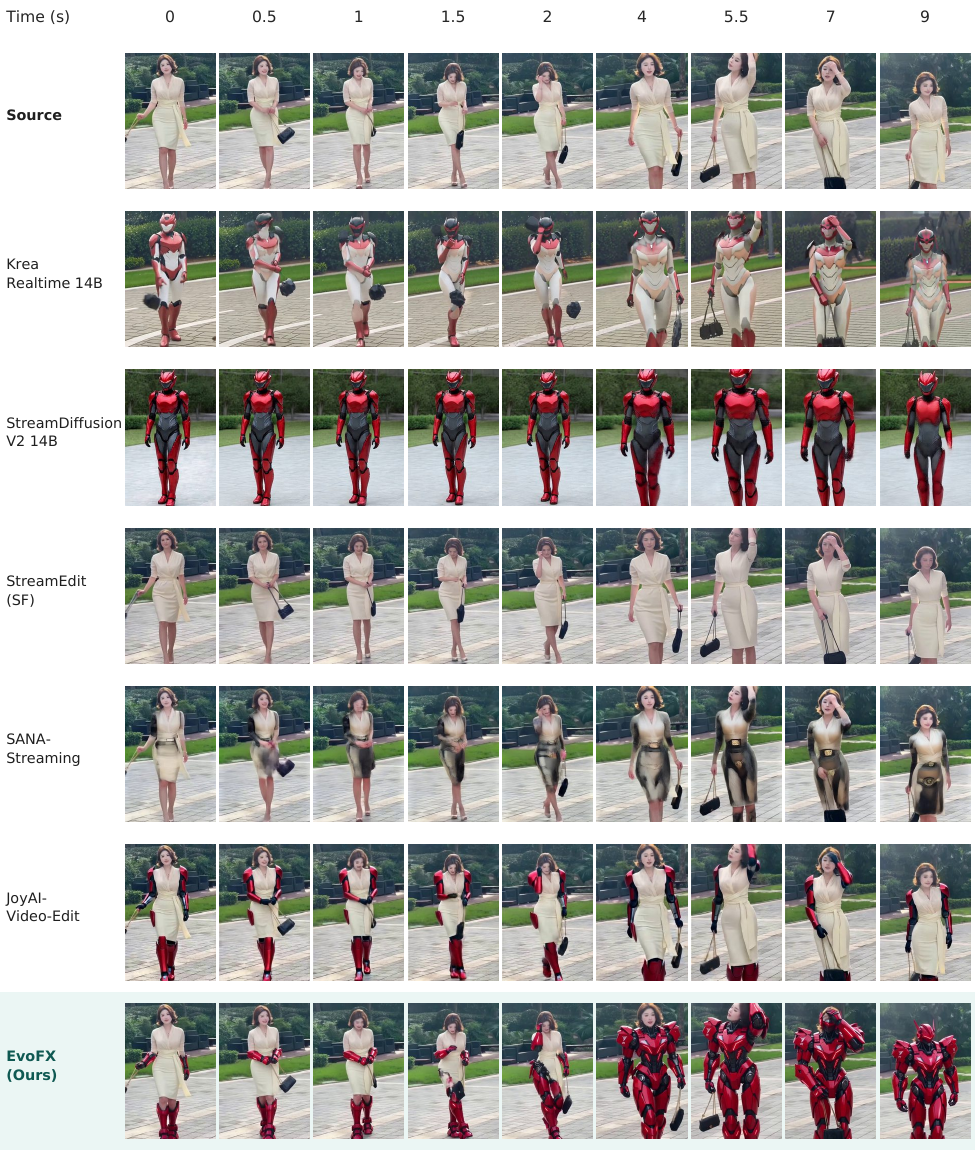}
\caption{\textbf{Armored transformation.} \baseline{} first adds armor to the forearms and shins, extends it to the thighs by 2\,s and the torso by 4\,s, and shows a closed helmet in the final sample at 9\,s. The subject's walking pose and raised arm remain recognizable. Krea and StreamDiffusionV2 show complete suits in the first sample. JoyAI adds limb armor, while the original light-colored clothing remains visible over the torso in the later samples.}
\label{fig:supp_jiqiren}
\end{figure}

\begin{figure}[p]
\centering
\includegraphics[width=\textwidth,height=0.82\textheight,keepaspectratio]{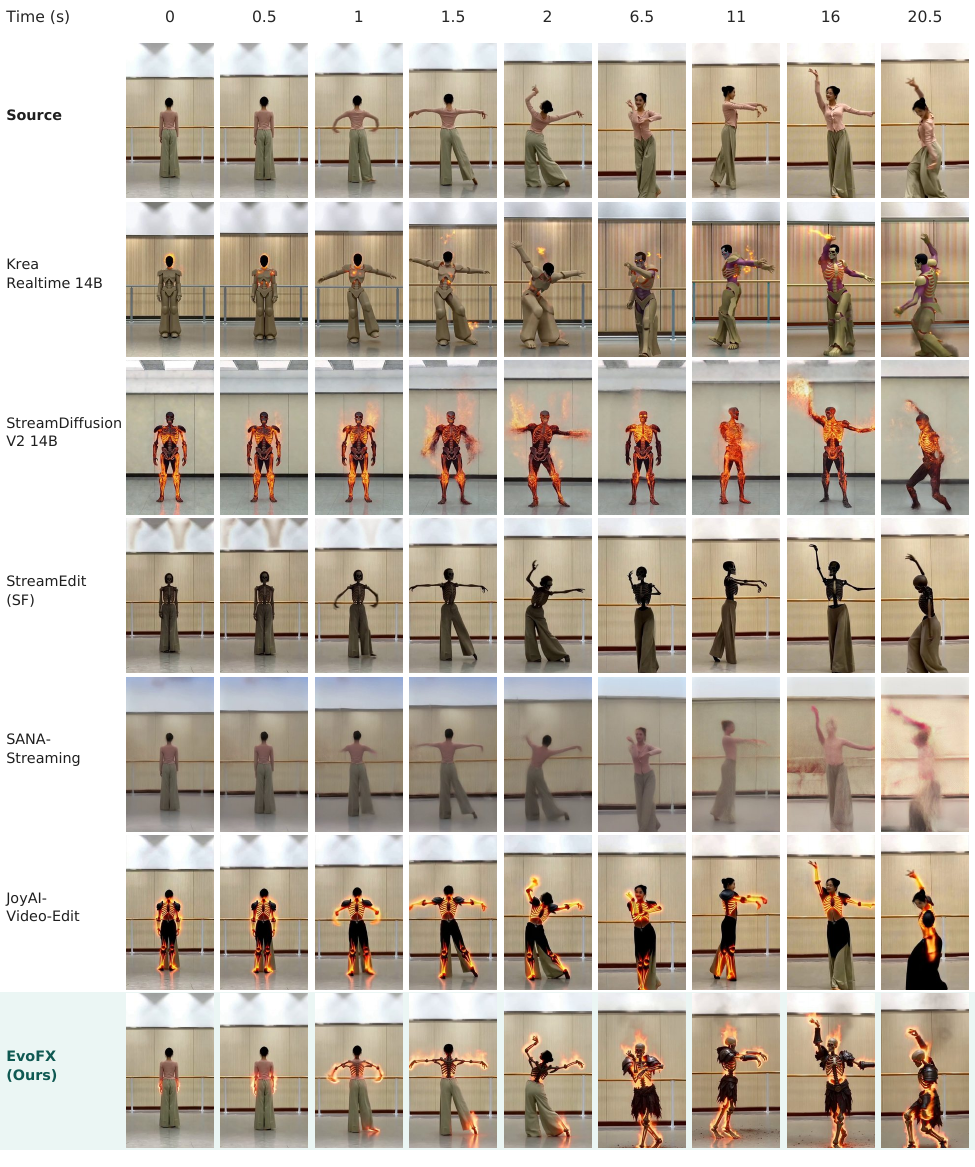}
\caption{\textbf{Flaming skeleton.} \baseline{} begins with flames around the hands, reveals ribs over the torso at 1--1.5\,s, and shows a skull and exposed leg bones by 6.5\,s. Later arm positions follow the source dancer's movement. StreamDiffusionV2 presents a complete burning skeleton from the first sample, facing forward while the source subject faces away. JoyAI adds flames and a skeletal torso early, but retains a human face in the 6.5 and 11\,s samples.}
\label{fig:supp_kulouzhanshi}
\end{figure}

\begin{figure}[p]
\centering
\includegraphics[width=\textwidth,height=0.82\textheight,keepaspectratio]{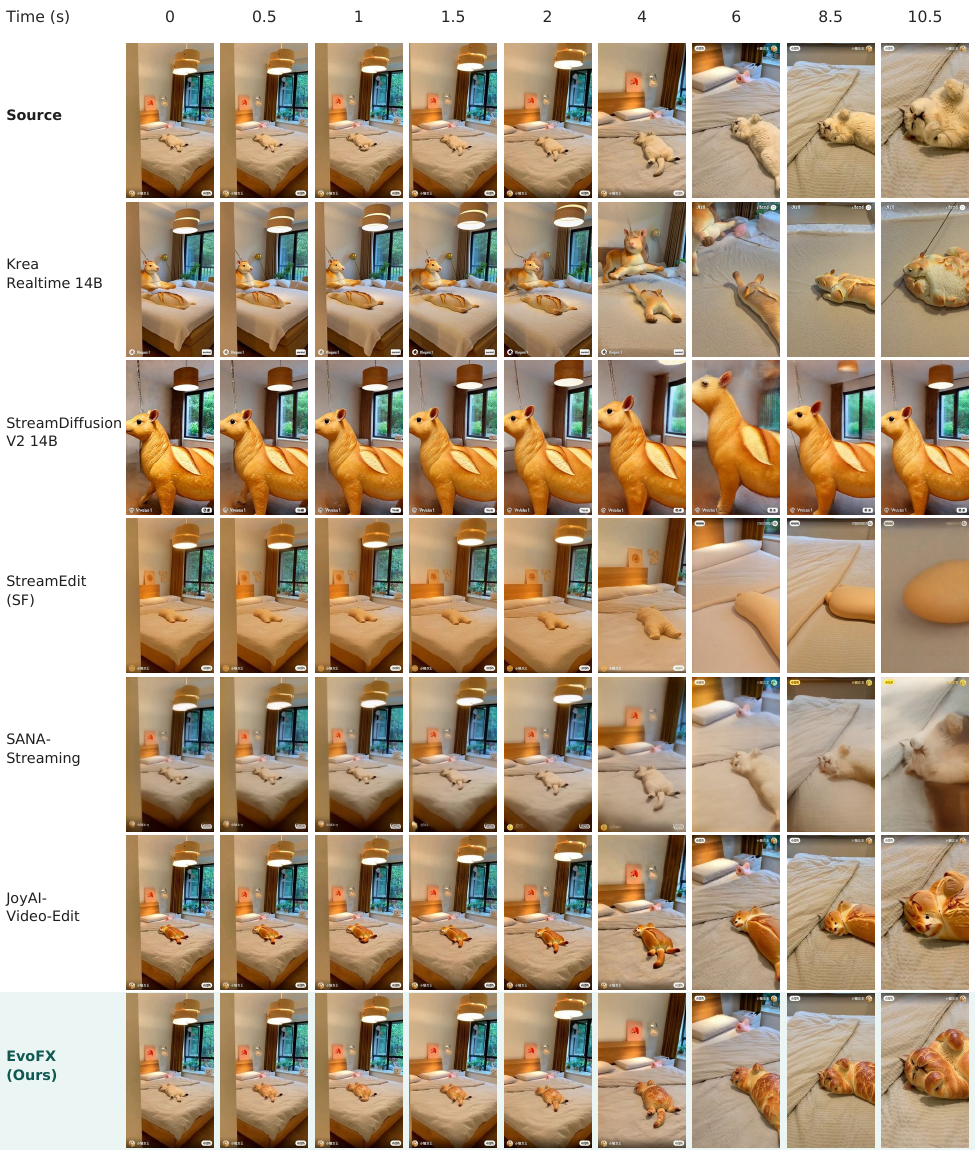}
\caption{\textbf{Bread transformation.} \baseline{} starts with the unedited cat, adds a browned crust over its body by 0.5\,s, and gives the limbs and head a bread-like appearance in the later close-ups. The cat remains in its reclining position on the bed. JoyAI also preserves this position, but already shows a bread-textured body in the first sample and retains a cat-like face later. StreamDiffusionV2 instead replaces the reclining cat with a large upright bread animal.}
\label{fig:supp_bread_animal}
\end{figure}

\begin{figure}[p]
\centering
\includegraphics[width=\textwidth,height=0.82\textheight,keepaspectratio]{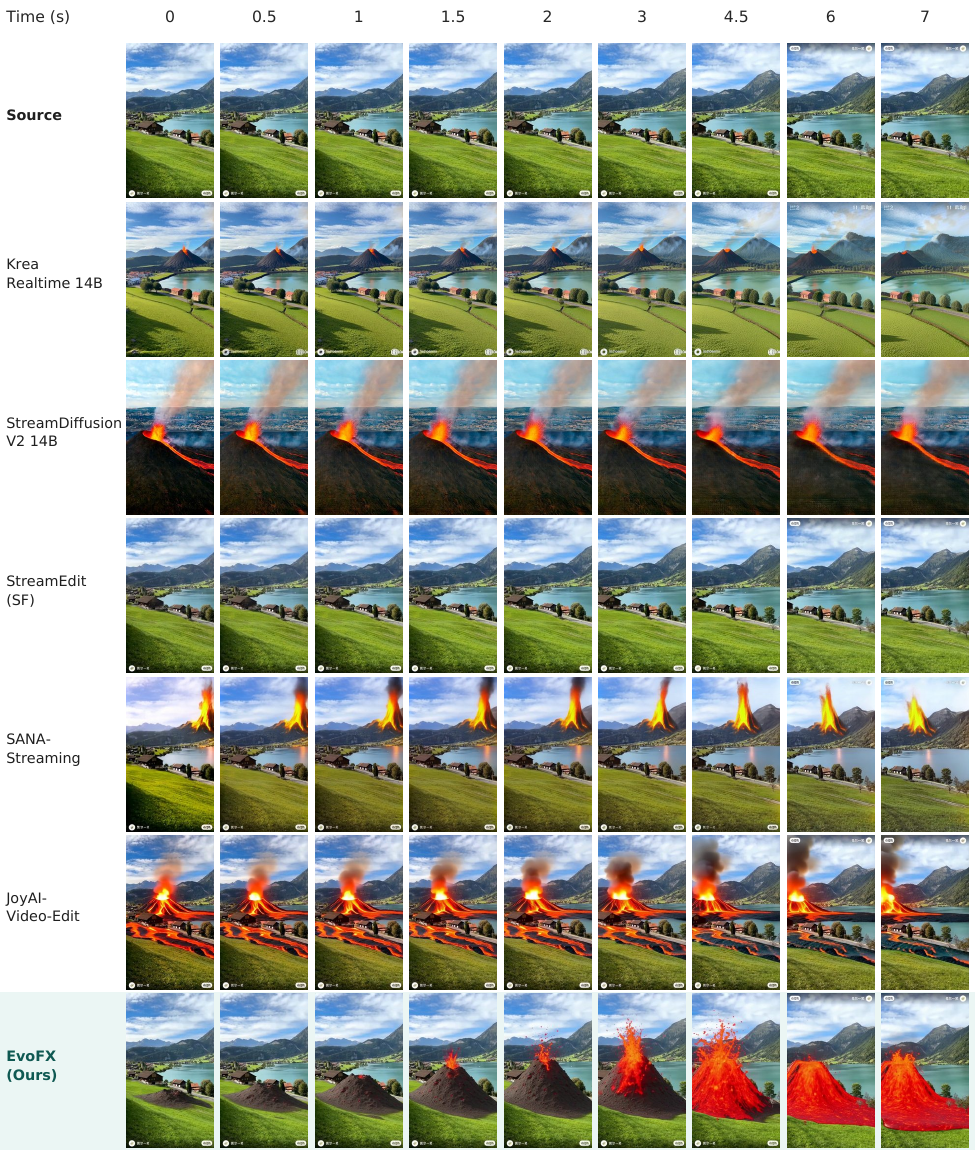}
\caption{\textbf{Volcanic eruption.} In \baseline{}, a low mound grows into a cone during the first second. Lava begins to erupt at 1.5\,s, rises higher at 2--4.5\,s, and covers the cone and nearby ground at 6--7\,s. The lake and distant mountains remain visible behind the eruption. Krea, SANA-Streaming, and JoyAI already show erupting volcanoes in the first sample. StreamDiffusionV2 replaces the lake scene with a closer view of a volcano.}
\label{fig:supp_volcano}
\end{figure}

\begin{figure}[p]
\centering
\includegraphics[width=\textwidth,height=0.82\textheight,keepaspectratio]{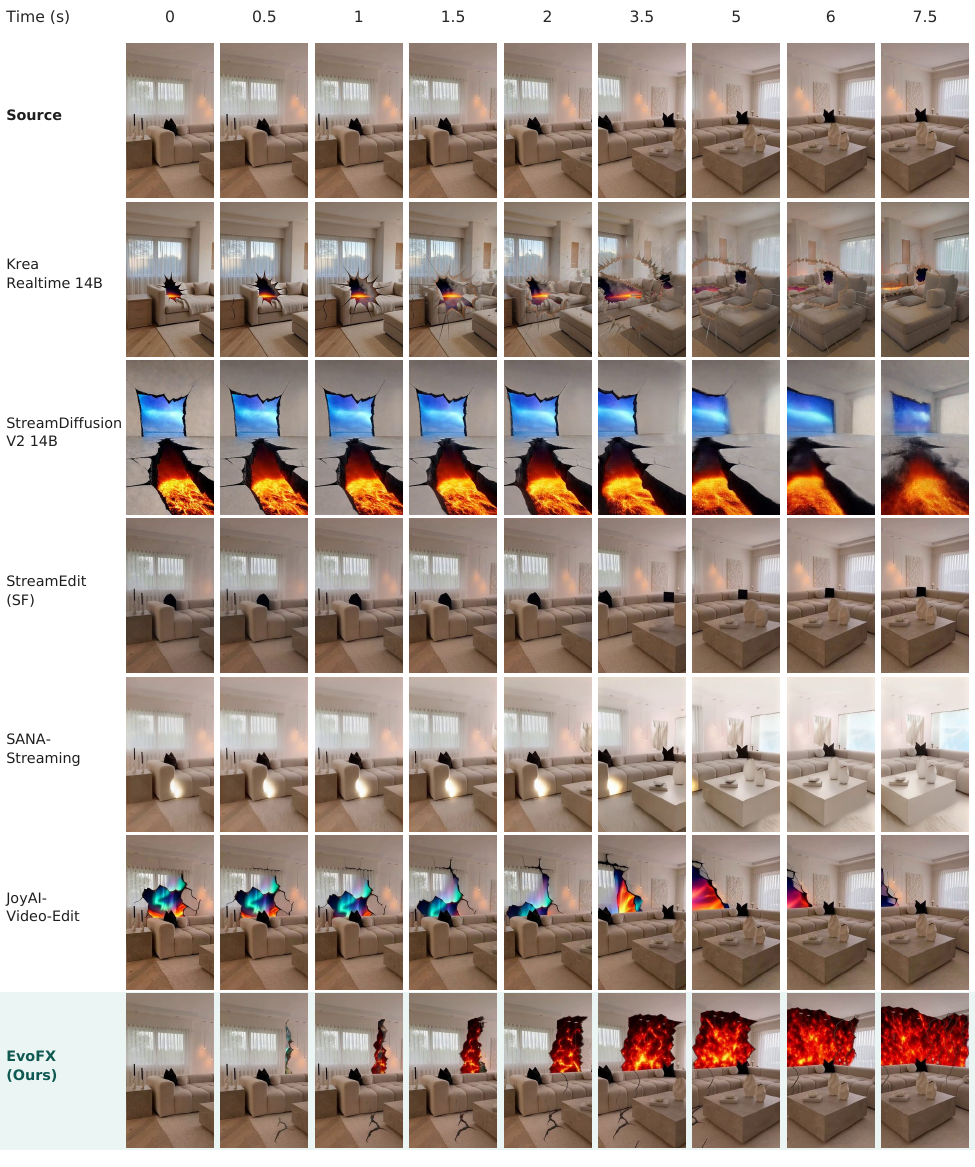}
\caption{\textbf{Spatial rift.} \baseline{} starts with an intact room. A narrow vertical tear appears at 0.5\,s and widens over subsequent samples; by 5--7.5\,s, a fiery opening occupies much of the wall behind the sofa. Cracks also extend across the foreground floor. JoyAI produces a colorful opening from the first sample. StreamDiffusionV2 shows a large rift immediately but removes the sofa and coffee table from the scene.}
\label{fig:supp_space_tear}
\end{figure}

\begin{figure}[p]
\centering
\includegraphics[width=\textwidth,height=0.82\textheight,keepaspectratio]{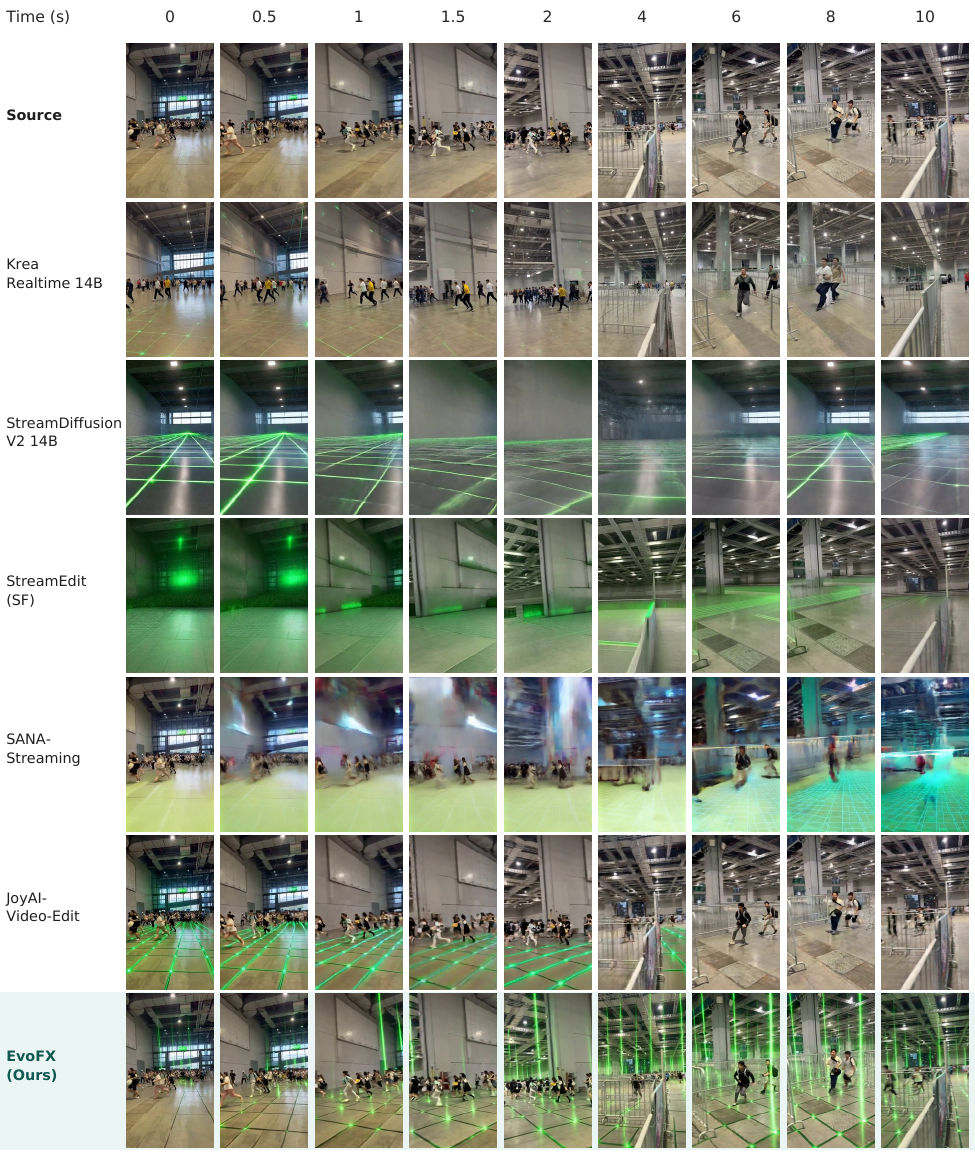}
\caption{\textbf{Laser grid.} \baseline{} adds green floor lines and vertical beams, with a denser grid visible by 2\,s. Both remain visible around the barriers and running people at 6--10\,s. JoyAI produces a clear floor grid in the early samples, but no visible grid around the runners in the 6--10\,s samples. StreamDiffusionV2 and StreamEdit add laser patterns while removing most of the people visible in the source.}
\label{fig:supp_green_laser}
\end{figure}

\begin{figure}[p]
\centering
\includegraphics[width=\textwidth,height=0.82\textheight,keepaspectratio]{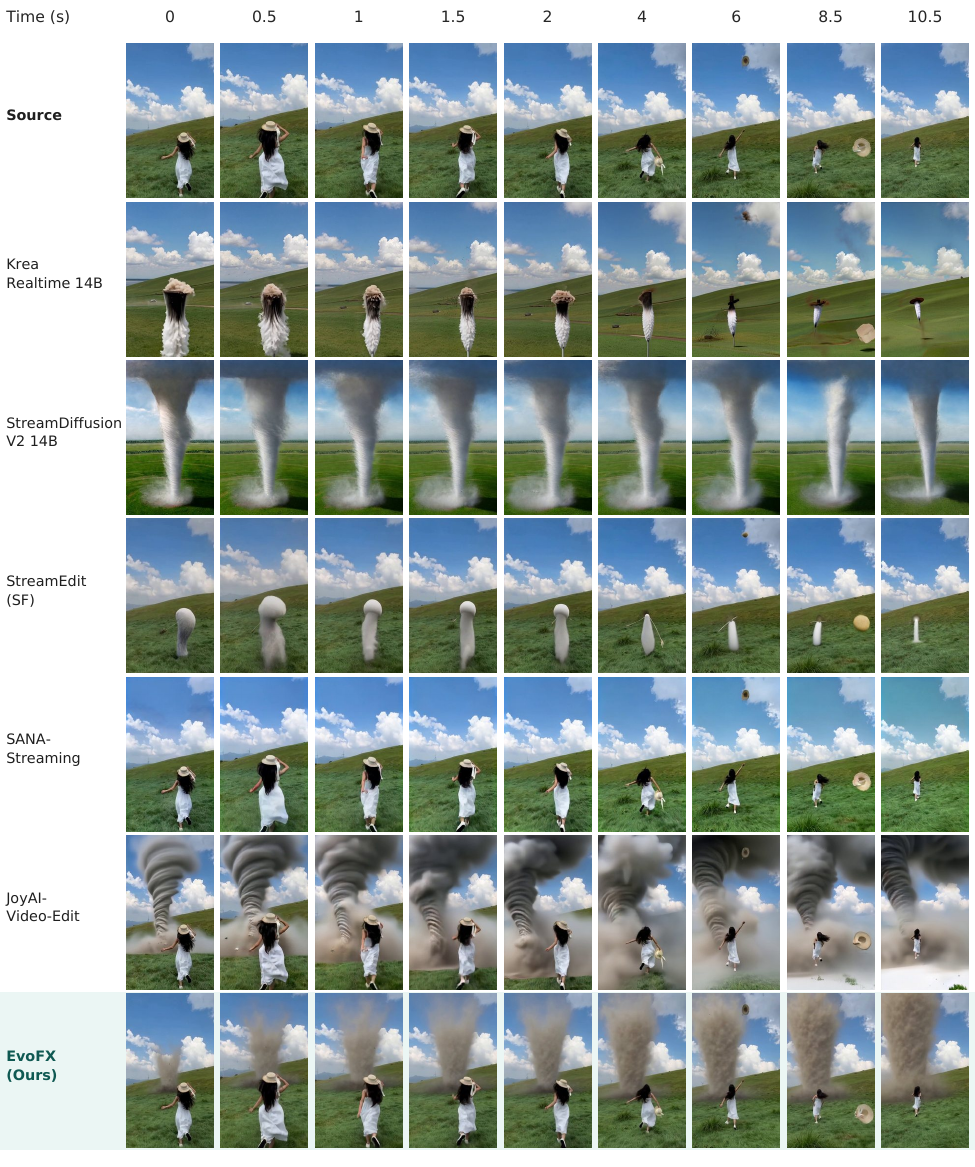}
\caption{\textbf{Tornado formation.} \baseline{} begins with a small dust cloud beyond the subject. It develops into a taller column over the next samples and fills more of the sky at 4--10.5\,s, while the person and the thrown hat remain visible. JoyAI also retains the person but shows a fully formed funnel from the first sample. StreamDiffusionV2 removes the person, and Krea and StreamEdit transform the person's body into a narrow column.}
\label{fig:supp_tornado}
\end{figure}

\begin{figure}[p]
\centering
\includegraphics[width=\textwidth,height=0.82\textheight,keepaspectratio]{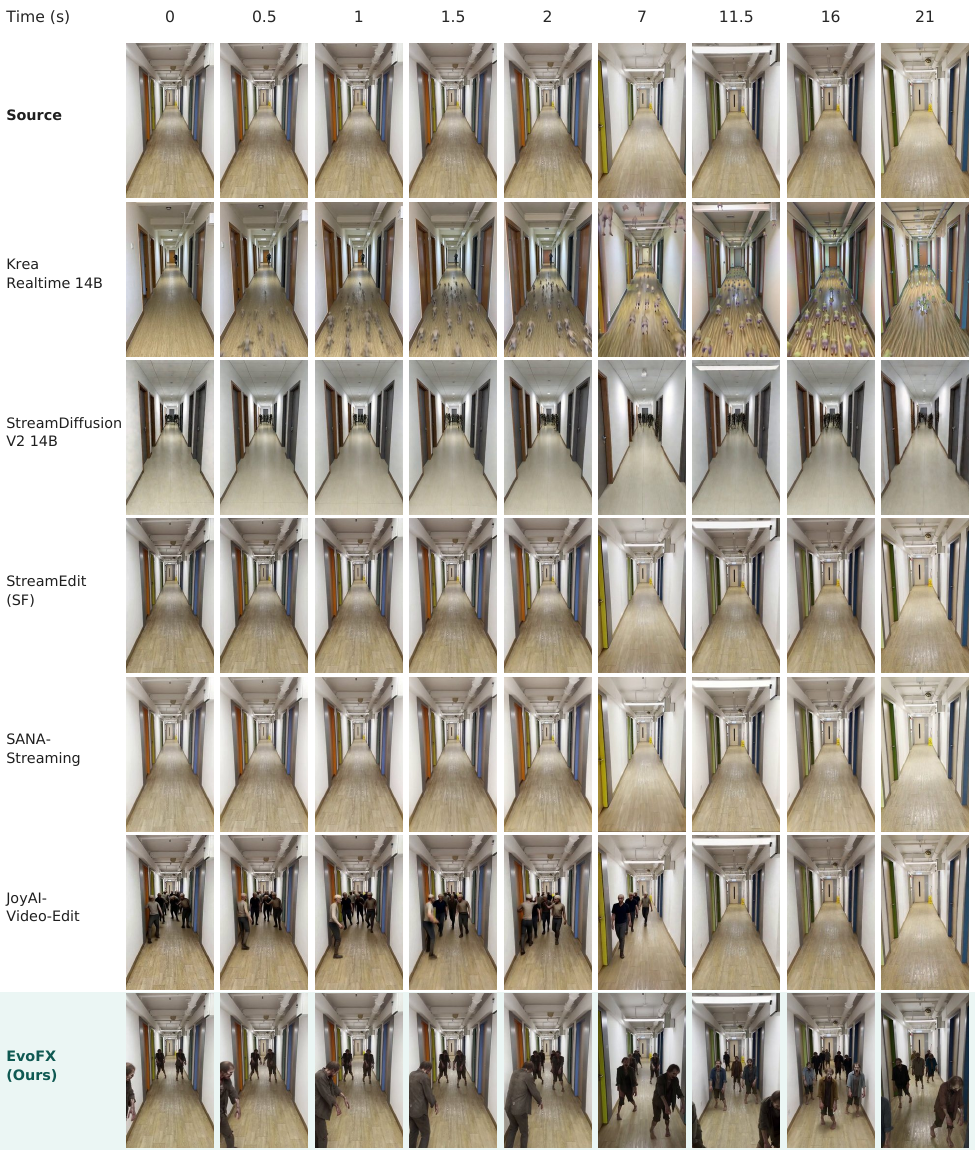}
\caption{\textbf{Zombie invasion.} \baseline{} places figures at several depths in the corridor; figures remain visible near the camera and farther down the hall at 7--21\,s. JoyAI generates an approaching crowd in the early samples, but the corridor is empty in its 11.5--21\,s samples. StreamDiffusionV2 keeps a small crowd near the far end of the hall, while StreamEdit and SANA-Streaming largely retain the empty source corridor.}
\label{fig:supp_zombie_invasion}
\end{figure}

Figures~\ref{fig:supp_water}--\ref{fig:supp_zombie_invasion} compare \baseline{} with Krea Realtime 14B~\cite{krearealtime}, StreamDiffusionV2 14B~\cite{streamdiffusionv2}, StreamEdit (SF)~\cite{streamedit}, SANA-Streaming~\cite{sanastreaming}, and JoyAI-Video-Edit~\cite{joyaiedit}, with one example per effect family. Each figure places the source above all six outputs at matched playback times. Samples are spaced 0.5 seconds apart at the onset, then span the remaining common playback interval. The captions describe visible intermediate states and later changes; the HTML videos show motion between these samples.

\clearpage
\clearpage
\clearpage
\clearpage
\clearpage
\clearpage
\clearpage
\clearpage
\clearpage
\clearpage
\clearpage
\clearpage
\clearpage
\clearpage
\clearpage
\clearpage

\section{Camera Revisits and Long-Term Memory}
\label{sec:supp_revisit}
Here, the source camera turns away from an edited region and later returns after that region has left the recent motion context. We compare \emph{Motion only} (recent context without long-term retrieval), our reproduction of Memory-V2V~\cite{memoryv2v}, and \emph{Ours} with geometry-guided memory. Each returned view is compared with the same method's earlier edit. The selected frames show the state before the turn, the intervening camera motion, and the revisit. We examine whether opened surfaces remain open, removed objects remain absent, and accumulated damage retains its spatial arrangement.

\begin{figure}[!ht]
\centering
\includegraphics[width=\textwidth,height=0.68\textheight,keepaspectratio]{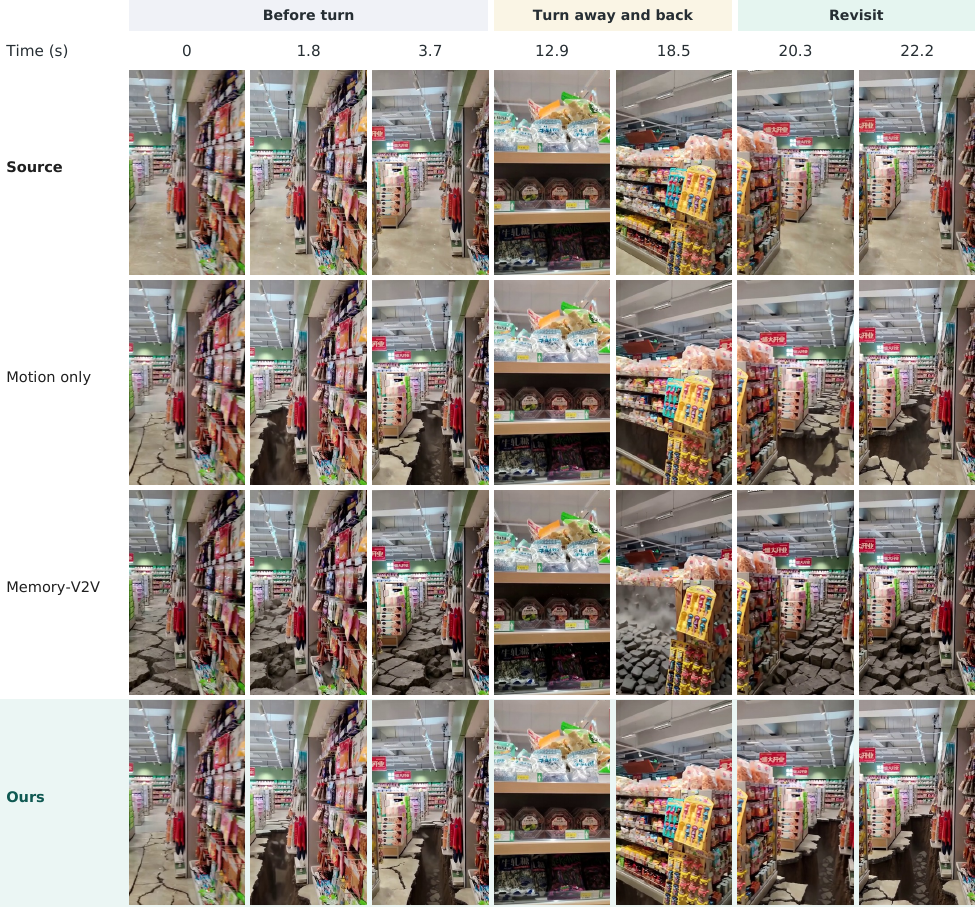}
\caption{\textbf{Floor collapse across a camera revisit.} Motion only and Ours both form a deep opening along the aisle at 1.8--3.7\,s. The camera then faces the shelves before returning to the aisle at 20.3--22.2\,s. In the returned views, Ours retains an elongated open channel between the displays. Motion only also retains damage, but broad floor fragments divide the opening into less continuous regions. Memory-V2V produces a dense pattern of broken slabs that remains visible on return.}
\label{fig:supp_revisit_taxian}
\end{figure}
\clearpage

\begin{figure}[p]
\centering
\includegraphics[width=\textwidth,height=0.76\textheight,keepaspectratio]{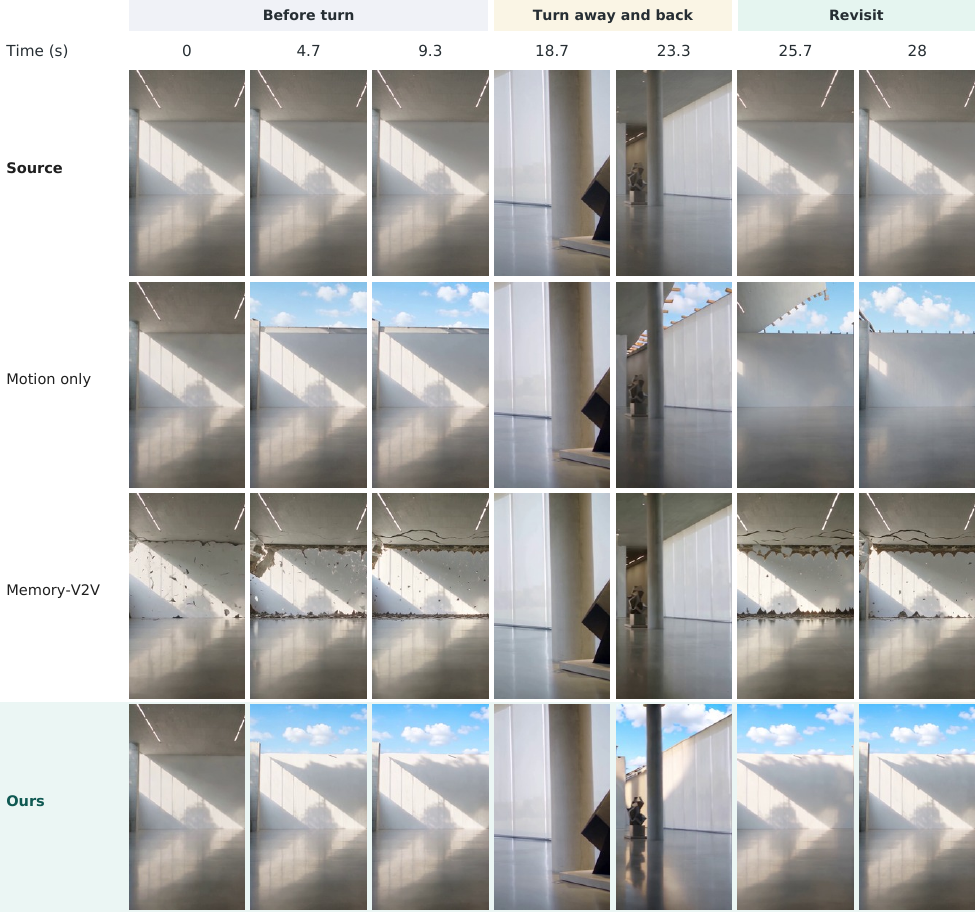}
\caption{\textbf{Roof lift-off across a camera revisit.} Motion only and Ours both expose the sky above the wall at 4.7--9.3\,s. After the camera turns toward the windows, a large roof panel reappears in Motion only at 25.7\,s and disappears again by 28\,s. Ours shows an open roof in both returned views. Memory-V2V retains cracked ceiling and wall surfaces across the turn, while much of the ceiling remains in place.}
\label{fig:supp_revisit_roof}
\end{figure}
\clearpage

\begin{figure}[p]
\centering
\includegraphics[width=\textwidth,height=0.76\textheight,keepaspectratio]{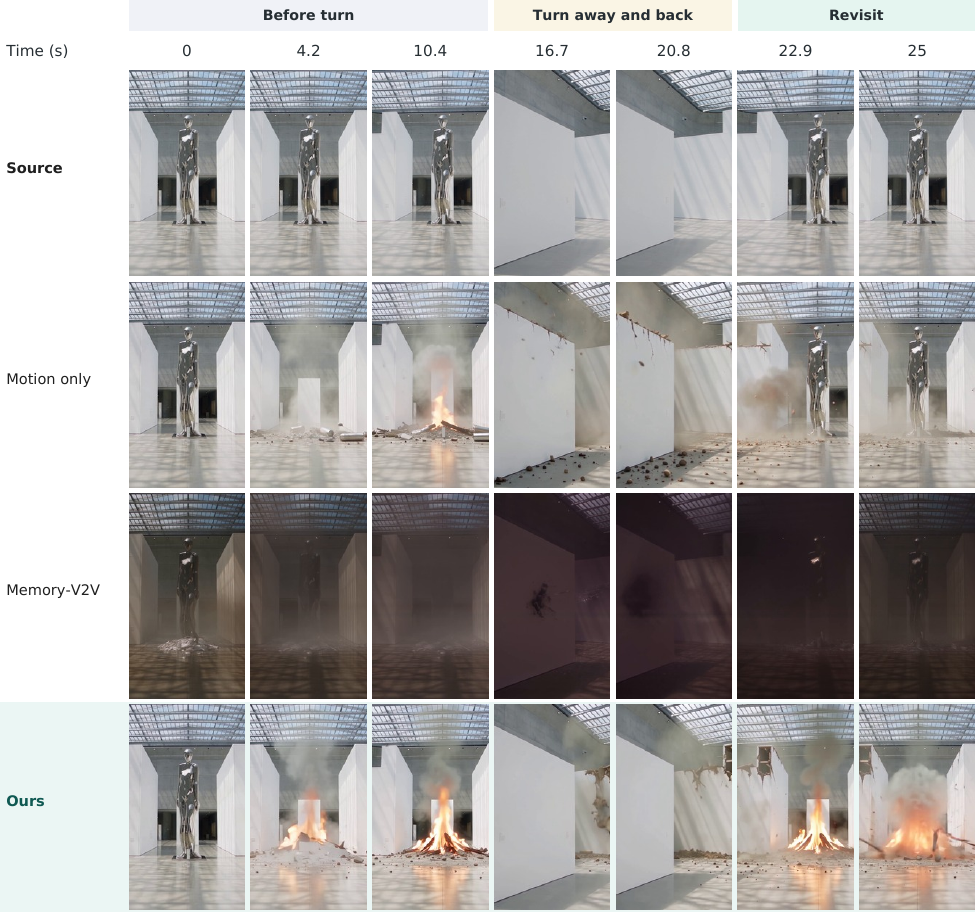}
\caption{\textbf{Explosion aftermath across a camera revisit.} In Motion only and Ours, the statue disappears during the initial explosion, leaving debris near its base. When the camera returns at 22.9--25\,s, the statue reappears in Motion only. In Ours, it remains absent, with fire and debris still visible at the former statue location. Memory-V2V leaves the statue visible in the early views and again in the final sample, with substantial darkening across the scene.}
\label{fig:supp_revisit_attack}
\end{figure}
\clearpage

\twocolumn
\section{Video Gallery}
\label{sec:supp_video}
The videos on the \href{https://\projectpageurl}{project page} complement the image comparisons in \cref{sec:supp_nonrevisit,sec:supp_revisit}. They show the onset and intermediate stages of each effect, as well as the camera motion connecting the views shown in the PDF. The \baseline{} outputs use the eight-step inference setting described at the start of this supplement.

\noindent\href{https://\projectpageurl/\#comparisons}{\textbf{Effect development.}}
Select an effect and click \emph{Play all} to compare the source and six model outputs at the same elapsed time. Use the shared timeline and playback speed control to inspect short transitions. Synchronized playback ends with the shortest clip. Select a video to view it at full size and watch the rest of the clip.

\noindent\href{https://\projectpageurl/\#memory}{\textbf{Camera revisits.}}
The side-by-side videos place Source, Motion only, Memory-V2V, and Ours from left to right. Follow the source camera through its turn, then compare each method's returned view with its own earlier output. The full sequences show both changes that persist throughout the return and changes that briefly revert before the effect develops again.
\end{document}